\documentclass{article}

\usepackage{microtype}
\usepackage{graphicx}
\usepackage{subcaption}
\usepackage{booktabs} 

\usepackage{hyperref}
\usepackage{bm}

\usepackage[preprint]{icml2027}

\usepackage{amsmath}
\usepackage{amssymb}
\usepackage{mathtools}
\usepackage{amsthm}

\usepackage[capitalize,noabbrev]{cleveref}

\theoremstyle{plain}
\newtheorem{theorem}{Theorem}[section]

\newtheorem{lemma}[theorem]{Lemma}

\theoremstyle{definition}
\newtheorem{definition}[theorem]{Definition}
\newtheorem{assumption}[theorem]{Assumption}
\theoremstyle{remark}
\newtheorem{remark}[theorem]{Remark}

\newcommand{\nbb}{\mathbb{N}}
\newcommand{\bz}{{z}}

\newcommand{\ibb}{\mathbb{I}}

\newcommand{\zcal}{\mathcal{Z}}

\newcommand{\ebb}{\mathbb{E}}

\newcommand{\rad}{\mathfrak{R}}
\newcommand{\rbb}{\mathbb{R}}
\newcommand{\pbb}{\mathbb{P}}

\usepackage[disable,textsize=tiny]{todonotes}
\usepackage[textsize=tiny]{todonotes}

\icmltitlerunning{Generalization Analysis of LoRA SGD}

\begin{document}

\twocolumn[
  \icmltitle{High-Probability Generalization Analysis of LoRA Training by SGD}



  \icmlsetsymbol{equal}{*}

  \begin{icmlauthorlist}
    \icmlauthor{Cheng Shou}{yyy}
    \icmlauthor{Yunwen Lei}{yyy}
  \end{icmlauthorlist}

  \icmlaffiliation{yyy}{Department of Mathematics, University of Hong Kong, Hong Kong, China}

  \icmlcorrespondingauthor{Yunwen Lei}{leiyw@hku.hk}

  \icmlkeywords{Machine Learning, ICML}

  \vskip 0.3in
]



\printAffiliationsAndNotice{}  

\begin{abstract}
We study the optimization and generalization of low-rank adaptation
(LoRA) when stochastic gradient descent updates both factors
simultaneously on a finite training set. Smoothness of the loss in
the weight matrix does not imply global smoothness in the factors,
so the analysis must also control their growth during training.
For nonnegative, smooth sample losses with bounded stochastic gradient variance, we establish a
high-probability rate of $\widetilde{\mathcal O}(T^{-1/4})$ for the
average squared empirical factor-gradient norm after $T$ iterations
depending only logarithmically on the inverse failure probability. Under an additional bounded-sublevel-set condition, the rate improves to $\mathcal{O}\bigl(T^{-1/2}\log(4/\delta)\bigr)$ for sufficiently large training samples.
To transfer these guarantees to the population gradients, we establish
a uniform convergence bound that adapts to the empirical second moment
of the factor gradients. Its dimension term reflects the parameter
efficiency of LoRA: it depends on the $r(m+n)$ trainable entries of
the two factors rather than the $mn$ entries of the full weight matrix.
For a suitable training horizon, we obtain high-probability bounds on the average squared population factor-gradient norm of order
$\widetilde{\mathcal O}\!\left(r^{3/2}\sqrt{(m+n)/N}\right)$ in the general case and
$\widetilde{\mathcal O}\!\left(r(m+n)/N\right)$ under the additional uniform bounded-sublevel-set condition. We complement our theoretical analysis with experiments that illustrate factor growth and stationarity along LoRA-SGD trajectories.
\end{abstract}

\section{Introduction}
A common approach in modern deep learning is to pretrain a foundation model on large-scale data and then fine-tune it for downstream tasks \citep{liu2019roberta,wei2021finetuned}. As model sizes grow, updating all parameters becomes increasingly costly. Parameter-efficient fine-tuning (PEFT) methods reduce this cost by updating only a small subset of the pretrained parameters or introducing lightweight trainable modules \citep{han2024parameter,xu2026parameter,ding2023parameter}. Empirical studies further suggest that effective learning and downstream adaptation can occur within low-dimensional parameter subspaces \citep{li2018measuring,aghajanyan2021intrinsic}, motivating the use of low-dimensional parameterizations for fine-tuning.

Low-rank adaptation (LoRA) \citep{hu2021lora} is a widely used PEFT method that represents a weight update through a low-rank factorization. Specifically, LoRA freezes a pretrained weight matrix $W_0\in\rbb^{m\times n}$ and learns an additive update $BA$, where $B\in\rbb^{m\times r}$ and $A\in\rbb^{r\times n}$, with $r\ll\min\{m,n\}$. The common initialization scheme samples the entries of $A$ from a Gaussian distribution and sets $B$ to zero. Several studies examine alternative initializations  \citep{zhu2024asymmetry,meng2024pissa}.

Convergence guarantees have been established in structured models and for modified update rules. \citet{dayi2024gradient} analyze low-rank fine-tuning in a two-layer teacher-student model with a rank-one perturbation and establish convergence guarantees for online SGD. \citet{zhang2025lora} characterize the alignment of LoRA adapters with singular subspaces of the initial full fine-tuning gradient and use this characterization to design a gradient-informed initialization. \citet{malinovsky2024randomized} develop a randomized asymmetric framework with convergence guarantees, while Bernoulli-LoRA probabilistically selects which factor to update \citep{sokolov2025bernoulli}. Recent work also examines the effect of quantization on finite-horizon LoRA convergence \citep{zhang2026convergence}.

Despite these advances, analyzing the original simultaneous two-factor
LoRA updates remains challenging. The bilinear parameterization
$(B,A)\mapsto W_0+BA$ means that the smoothness of the loss in the adapted
weight matrix does not generally imply global smoothness in the factors.
Consequently, standard smooth nonconvex optimization tools do not
apply directly.

Existing analyses study LoRA convergence for a general objective's gradient defined
on the adapted weight matrix. For simultaneous LoRA gradient descent
(LoRA-GD), \citet{mu2025convergence} bound the minimum squared
factor-gradient norm over $T$ iterations by $\mathcal{O}(1/\log T)$.
\citet{wang2026convergence} sharpen this bound to
$\mathcal{O}(T^{-\frac{1}{2}})$ and establish convergence guarantees for
normalized stochastic variants. They also show that, under finite-variance
noise, the expected factor-gradient norm of ordinary LoRA-SGD can be
infinite. More recently, an analysis under generalized smoothness
establishes an $\mathcal O(T^{-1/4})$ rate for the average squared factor-gradient
norm of ordinary LoRA-SGD at fixed confidence, with polynomial
dependence on the inverse failure probability $1/\delta$
\citep{anonymous2027convergence}.

For a fixed training set $S=\{z_i\}_{i=1}^N$, the preceding
optimization bounds apply directly to the empirical risk
$J_S(B,A)=N^{-1}\sum_{i=1}^N f(BA;z_i)$ whenever their respective
assumptions hold. In particular, the high-probability bound in
\citep{anonymous2027convergence} retains its polynomial
dependence on the inverse failure probability $1/\delta$ under this
specialization. This raises our first question:

\medskip
\noindent\textbf{Q1.} \emph{Can we improve the convergence complexity of empirical risk training by LoRA-SGD under regularity conditions on the
individual sample loss?}
\medskip

Besides the convergence of the gradient of empirical risk, the test performance of trained model is studied as a problem called \textit{generalization gap} which measures the difference between the empirical gradient and its population counterpart.
A standard approach in
nonconvex learning is to bound this gap uniformly over a parameter
region containing the iterates
\citep{mei2018landscape,foster2018uniform,li22q,kratsios2025sharp}.
LoRA reduces the number of trainable
parameters from $mn$ to $r(m+n)$, suggesting that its generalization
bounds could reflect this parameter efficiency. The difficulty is
that controlling $BA$ alone does not control the factor gradients:
For $c>0$, replacing $(B,A)$ by $(cB,A/c)$ leaves $BA$ unchanged and multiplies the gradients with respect to $B$ and $A$ by $c^{-1}$ and $c$, respectively. Extending the analysis
therefore requires simultaneous control of both factors along the
LoRA-SGD trajectory. This raises
the second question:


\medskip
\noindent\textbf{Q2.} \emph{Can we extend the existing high-probability analysis of SGD
to LoRA-SGD while reflecting the reduction in the number of trainable parameters?}
\medskip

We answer both questions affirmatively. Our contributions are as follows.

\begin{itemize}

\item \textbf{High-probability convergence of LoRA-SGD.}
We show
that, with probability at least $1-\delta$, the average squared empirical
factor-gradient norm of LoRA-SGD is
$\mathcal{O}(T^{-1/4}\log(4T/\delta))$. This retains the $T^{-1/4}$ iteration rate of
\citet{anonymous2027convergence} up to logarithmic factors while
improving the dependence on $1/\delta$ from polynomial to logarithmic. Under the additional bounded-sublevel-set assumption, the rate improves to  $\mathcal{O}(T^{-1/2}\log(4/\delta))$.

\item \textbf{Uniform convergence of LoRA factor gradients.}
We extend the uniform gradient analysis in \citep{lei2026towards} to
the factorized objective by bounding
$\|\nabla J(B,A)-\nabla J_S(B,A)\|_F$ uniformly over a class that
controls both the factors and their product. The leading term depends
on the empirical second moment of the sample gradients at each pair
$(B,A)$, so the bound is sharper where this second moment is small.
By covering the factor pairs directly, we obtain a complexity term
governed by the number of trainable parameters $r(m+n)$ rather than
the ambient dimension $mn$.

\item \textbf{High-probability population stationarity guarantees.}
Combining the optimization and uniform convergence results with a suitable training horizon, we bound
the average squared population gradient norm bound of order
$\widetilde{\mathcal O}\!\left(
r^{3/2}\sqrt{(m+n)/N}\right)$. Under an additional bounded-sublevel-set assumption, the rate decays at $\widetilde{\mathcal O}\bigl(r(m+n)/N\bigr)$.
\end{itemize}

We establish high-probability bounds on the average squared population factor-gradient norm along the finite-sum SGD trajectory when both LoRA factors are updated simultaneously.

\subsection{Related Works}

\paragraph{LoRA variants and related theory.}
Several variants of LoRA reduce the cost of fine-tuning in different ways.
QLoRA reduces memory use by training low-rank adapters on a frozen,
quantized pretrained model \citep{dettmers2023qlora}. NoLA reduces the
number of trainable parameters by expressing each factor as a linear
combination of fixed random matrices and learning only the coefficients
\citep{koohpayegani2023nola}. LoRA+ retains the original factorization
but assigns different learning rates to the two factors
\citep{hayou2024lora+}. Other parameter-efficient methods use different
parameterizations: SVDiff fine-tunes the singular values of pretrained
weight matrices \citep{han2023svdiff}, whereas BOFT learns orthogonal
transformations with a butterfly structure \citep{liu2024parameter}.

Theoretical studies have examined both what LoRA can represent and how
its factors evolve during training. \citet{zeng2024expressive} analyze
the expressive power of low-rank adaptation, while kernel-based analyses
study fine-tuning dynamics and the optimization landscape in the neural
tangent kernel regime \citep{malladi2023kernel,kim2025lora}. A related
line of work examines the distinct roles of the two factors and the
consequences of adapting them asymmetrically
\citep{zhu2024asymmetry,kratsios2025sharp}. We study ordinary LoRA-SGD in the standard LoRA parameterization
$W_0+BA$. The pretrained weight matrix $W_0$ remains fixed, and each
stochastic gradient step updates both factors $B$ and $A$ simultaneously.

\paragraph{Uniform convergence for generalization.}
The output of a learning algorithm typically depends on the training
sample, as in empirical risk minimization. Classical analyses of convex
learning problems account for this dependence by controlling the uniform
deviation between empirical and population risks over a
hypothesis class
\citep{bartlett2002rademacher,lei2021generalization,hieu2025generalization}.
For smooth nonconvex problems, uniform convergence of empirical
gradients to their population counterparts allows us to combine
empirical convergence guarantees with generalization bounds to
control the population gradient norm
\citep{mei2018landscape,foster2018uniform,
lei2026towards}. In the LoRA setting,
recent work uses uniform convergence to study the asymmetry between
the two adapter factors \citep{kratsios2025sharp}. Our analysis
establishes uniform convergence of the factor gradients over a class
of factor pairs with joint norm bounds.


\paragraph{High-probability bounds for SGD.}
Much of the early work on high-probability guarantees for SGD focused
on convex learning problems, with bounds on both optimization error
\citep{gorbunov2020stochastic,harvey2019tight}
and generalization error
\citep{feldman2019high,lei2021generalization}.
A complementary line of work establishes high-probability guarantees
for SGD and its variants in nonconvex settings
\citep{li2020high,ghadimi2013stochastic,lei2021learning,
li22q}. In LoRA, the additional challenge is that SGD updates
the factors $(B,A)$, whereas the loss is assumed to be smooth in their
product $BA$. Our analysis therefore controls both factors along the
training trajectory.

\section{Problem Formulation}
\textbf{Notation:} 
For a matrix $A$, let $\|A\|_F$ denote the Frobenius norm and $\|A\|_2$ denote the spectral norm. The indicator function $\ibb_{[\cdot]}$ returns the value $1$ if the argument holds, and $0$ otherwise. We say $a \lesssim b$ (resp. $b\lesssim a$)  if there exists some universal constant $c>0$ (independent of $a$ and $b$) such that $ a \le cb$ (resp. $b\leq ca$). We use the notation $a \asymp b$ if both $a\lesssim b$ and $b \lesssim a$. We use standard big-$\mathcal O$ notation and $\widetilde{\mathcal O}(\cdot)$ to suppress logarithmic factors.

Let $\rho$ be a probability measure on the sample space
$\mathcal Z=\mathcal X\times\mathcal Y$, where
$\mathcal X\subseteq\mathbb R^d$ and $\mathcal Y \subset \rbb$.
Let $S=\{z_1,\ldots,z_N\}$ consist of $N$ independent samples
drawn from $\rho$. Consider a loss function
$\ell:\mathbb R^{m\times n}\times\mathcal Z\to\mathbb R$
that is differentiable in its matrix argument, and let
$W_0\in\mathbb R^{m\times n}$ denote a fixed pre-trained weight
matrix. Writing $W$ for the trainable weight update, we absorb
$W_0$ into the sample loss by defining
\[
f(W;z):=\ell(W_0+W;z).
\]
Low-rank adaptation (LoRA) parameterizes the trainable update as
$W=BA$, where $B\in\mathbb R^{m\times r}$,
$A\in\mathbb R^{r\times n}$, and
$r\ll\min\{m,n\}$ is a prescribed rank budget. Define the empirical risk and population risk as
\begin{equation}\label{eq:LoRA-risk}
 F_S(BA)=\frac{1}{N}\sum_{i=1}^N f(BA; z_i), \quad   F(BA) = \mathbb{E}_{\bm{z}}[f(BA; z)].
\end{equation}
The empirical and population objectives in the factor variables
are defined by
\[
J_S(B,A):=F_S(BA),
\qquad
J(B,A):=F(BA).
\]
We study the convergence of SGD for this
factorized problem under regularity assumptions on the loss as
a function of $W$. The central challenge is to control the evolution
of both factors, since smoothness in $W$ does not generally imply
global smoothness in $(B,A)$.
We regard the gradient of $J_S$ as an ordered pair of matrices.
By the chain rule, we know
\begin{equation}\label{grad}
\begin{aligned}
\nabla J_S(B,A)
&:=\bigl(\nabla_B J_S(B,A),\,\nabla_A J_S(B,A)\bigr)\\
&=\bigl(\nabla F_S(BA)A^\top,\,B^\top\nabla F_S(BA)\bigr),
\end{aligned}
\end{equation}
where $\nabla_B J_S(B,A)$ and $\nabla_A J_S(B,A)$ denote
the gradients with respect to $B$ and $A$, respectively,
and $\nabla F_S(BA)$ denotes the gradient of $F_S$ with
respect to $W$, evaluated at $W=BA$. For the squared Frobenius norm of an ordered pair of matrices, we use
the convention $\|(B,A)\|_F^2 := \|B\|_F^2 + \|A\|_F^2$.

We train the low-rank factors $A$ and $B$ simultaneously by the following LoRA-SGD method:
\begin{equation}\label{LoRA-SGD}
\begin{aligned}
A_{t+1}&=A_t-\eta_t\nabla_A f(B_tA_t;\bz_{i_t}),\\
B_{t+1}&=B_t-\eta_t\nabla_B f(B_tA_{t};\bz_{i_t}), \quad t \in [T],
\end{aligned}
\end{equation}
where $i_1,\ldots, i_T$ are drawn independently from the uniform distribution over $[N]:=\{1,\ldots,N\}$. We assume the initialization is fixed. Our aim is to study the generalization behavior of $(A_t,B_t)$ as measured by the corresponding population gradients, i.e., $\|\nabla J(B_t,A_t)\|_F^2=\|\nabla_B J(B_t,A_t)\|_F^2+\|\nabla_A J(B_t,A_t)\|_F^2$.

Our generalization analyses require the following standard assumptions widely used in the literature~\citep{mu2025convergence, wang2026convergence,chen2026stability}. Assumption~\ref{ass:smoothness} imposes a smoothness assumption on $f$, while Assumption~\ref{ass:variance} imposes a bounded variance assumption.

\begin{assumption}\label{ass:smoothness}
Let $L\geq 1$. For any $\bz$, we assume $f(\cdot;\bz)$ is non-negative and $L$-smooth in the sense that
\[
\|\nabla f(W;\bz)-\nabla f(W';\bz)\|_F\leq L\|W-W'\|_F
\]
for all $W,W'\in\rbb^{m\times n}$.
\end{assumption}

\begin{assumption}\label{ass:variance}
Assume there exists $\sigma>0$ such that, for every $S\in \zcal^N$ and $W\in \rbb^{m\times n}$, 
\[
\frac{1}{N}\sum_{i=1}^N\|\nabla f(W;z_{i})-\nabla F_S(W)\|_F^2\le \sigma^2.
\]
\end{assumption}

\section{Main Results}
Our generalization analysis builds on the following decomposition~\citep{lei2021learning}
\begin{equation}\label{eq:error-decomp}
\begin{aligned}
&\frac{1}{T}\sum_{t=1}^{T}\|\nabla J(B_t,A_t)\|_F^2\\
&\le
\frac{2}{T}\sum_{t=1}^{T}
\|\nabla J(B_t,A_t)-\nabla J_S(B_t,A_t)\|_F^2\\
&\quad+\frac{2}{T}\sum_{t=1}^{T}\|\nabla J_S(B_t,A_t)\|_F^2.
\end{aligned}
\end{equation}
We call the first term  the \emph{generalization gap}, which captures the deviation between population and empirical gradients at the LoRA-SGD iterates. We call the second term the
\emph{optimization error}, which quantifies the average squared
empirical gradient norm. We will use the uniform convergence
of gradients to control the generalization gap in Section~\ref{sec:uniform-convergence}. The optimization error will be controlled by the tools in optimization theory in Section~\ref{sec:optimization}.

\subsection{Uniform Convergence of Gradients}\label{sec:uniform-convergence}
To study the generalization gap of LoRA SGD, we need to establish the quantitative connection between
population and empirical gradients at the output of the algorithm.  Since the
output depends on the training sample, we turn to the uniform
deviation between population and empirical gradients over the
whole function class. The uniform deviation depends on the complexity of function classes. There are various complexity measures of function classes, including VC dimension, covering numbers \citep{bartlett2017spectrally}, and Rademacher complexity \citep{bartlett2002rademacher}. In this section, we mainly use the Rademacher complexity and covering number (See Section~\ref{sec:proof-unif-conv} for the definition and relevant established results).

Before diving into the main theorem, we introduce the following notations: For any $z \in \mathcal Z$, denote the joint sample gradient as
$
h_{B, A}(z)= (\nabla f(BA;z)A^\top, B^\top\nabla f(BA; z)).
$
Then
\begin{equation}\label{risk-in-h}
\begin{aligned}
\ebb_{z}[h_{B,A}(z)] &= \nabla J(B, A),\\
\frac{1}{N}\sum_{i=1}^N h_{B, A}(z_i) &= \nabla J_S(B, A).
\end{aligned}
\end{equation}
Assumption~\ref{ass:variance} then implies
\[
\begin{aligned}
&\frac{1}{N}\sum_{i=1}^{N}\Big\|h_{B,A}(z_i)-\frac{1}{N}\sum_{j=1}^{N}h_{B,A}(z_j)\Big\|_F^2\\
&\le \frac{1}{N}\sum_{i=1}^{N}\|\nabla f(BA;z_i)-\nabla F_S(BA)\|_F^2\big(\|A\|_2^2+\|B\|_2^2\big)\\
&\leq \sigma^2\big(\|A\|_2^2+\|B\|_2^2\big),
\end{aligned}
\]
where we have used the standard matrix norm inequality
$\|B_1B_2\|_F\leq \|B_1\|_2\|B_2\|_F$.
Thus, Assumption~\ref{ass:variance} alone does not yield a uniform
variance bound for $h_{B,A}(z_i)$ without additional control of
$\|A\|_2^2+\|B\|_2^2$.
Then, the convergence analysis of LoRA-SGD requires control of $\|A_t\|_2^2+\|B_t\|_2^2$ along the training trajectory.\\ 
Furthermore, we define the empirical and population second moments by
\[
\begin{aligned}
&V_S(B,A):= \frac{1}{N}\sum_{i=1}^{N}\|h_{B,A}(z_i)\|_F^2\\
&= \frac{1}{N}\sum_{i=1}^{N}
\Bigl(
\|B^\top\nabla f(BA;z_i)\|_F^2
+\|\nabla f(BA;z_i)A^\top\|_F^2
\Bigr),
\end{aligned}
\]
and
\[
\begin{aligned}
&V(B,A)
:= \ebb_z\|h_{B,A}(z)\|_F^2\\
&= \ebb_z\Bigl(
\|B^\top\nabla f(BA;z)\|_F^2
+\|\nabla f(BA;z)A^\top\|_F^2
\Bigr).
\end{aligned}
\]
Throughout this paper, we assume that $b := \sup_{z}\|\nabla f(0;z)\|_F < \infty$ and $f_0 := \sup_{z\in \mathcal Z}f(B_1 A_1;z)< \infty$.
For any deterministic $C, R>0$, define the following class
\begin{equation}\label{HCR}
\mathcal H_{C, R} :=\{(B, A): \|A\|_2^2+\|B\|_2^2 \le C, \|BA\|_F \le R\}.
\end{equation}
The joint factor bound $C$ controls the amplification introduced by the chain rule, while the product bound  $R$ controls the sample gradients through smoothness.
Use  $\Gamma_{C,R}$  to denote the complexity
\begin{equation}\label{eq:uniform-complexity}
\Gamma_{C, R}:= r(m+n)\log{\bigg(6N\sqrt{r}\big(1+\frac{LC}{b+LR}\big)\bigg)}.
\end{equation}
The following theorem studies the uniform convergence over $\mathcal H_{C,R}$ by $\Gamma_{C,R}$.

\begin{theorem}[Uniform convergence over $\mathcal H_{C,R}$]\label{thm:uniform-convergence}
Fix $\delta\in (0,1)$, $C, R>0$.
With probability at least $1-\delta$, for any $(B,A)\in \mathcal H_{C, R}$ defined in Eq.~\eqref{HCR}, there holds
\begin{equation}\label{eq:unif-conv-grad}
\begin{aligned}
&\|\nabla J(B,A)-\nabla J_S(B,A)\|_F
\lesssim \\
&\sqrt{\frac{V_S(B,A)}{N}\big(\Gamma_{C,R}+\log{(4/\delta)}\big)}+\frac{\sqrt{C}(b+LR)}{N}\\
&\big(\Gamma_{C,R}+\log{(4/\delta)}\big).
\end{aligned}
\end{equation}
\end{theorem}

\begin{remark}[Comparison with existing works]
The work~\citep{lei2021learning} gives, with probability at least $1-\delta$,
\begin{equation}\label{lei2021}
\begin{aligned}
\sup_{\|W\|_F\le R}
&\|\nabla F(W)-\nabla F_S(W)\|_F\\
&\lesssim
(b+LR)\sqrt{\frac{mn+\log(1/\delta)}{N}}.
\end{aligned}
\end{equation}
\citet{lei2026towards} improves the bound by incorporating the empirical second-order moment of gradients. The results state that, with probability
at least $1-\delta$, for any $W$ with $\|W\|_F\le R$
\begin{align}
&\|\nabla F(W)-\nabla F_S(W)\|_F\notag\\
&\lesssim
\left(\frac1N\sum_{i=1}^N
\|\nabla f(W;z_i)\|_F^2\right)^{\frac{1}{2}}
\sqrt{\frac{mn\log(RN)+\log(1/\delta)}{N}}\notag\\
&\quad+
(b+LR)\frac{mn\log(RN)+\log(1/\delta)}{N}.\label{lei2025}
\end{align}
Note that Eq.~\eqref{lei2025} replaces $b+LR$ by $\big(\frac1N\sum_{i=1}^N
\|\nabla f(W;z_i)\|_F^2\big)^{\frac{1}{2}}$, which depends on the particular model under consideration. While Eq.~\eqref{lei2025} also involves $b+LR$ in the last term, this term may not be the dominating one as there is a factor $1/N$.
Theorem~\ref{thm:uniform-convergence} retains the empirical
second-moment dependence of \citet{lei2026towards}, but
controls gradients with respect to the LoRA factors.
For the factor gradient $h_{B, A}(z)$
\begin{equation}\label{eq:compare-unifom}
\begin{aligned}
\|h_{B, A}(z)\|_F^2
&= \|B^\top \nabla f(BA;z)\|_F^2+\|\nabla f(BA; z)A^\top\|_F^2\\
&\le(\|A\|_2^2+\|B\|_2^2)\|\nabla f(BA;z)\|_F^2,
\end{aligned}
\end{equation}
where we have used the matrix product norm inequalities.
Thus the amplification is at $C$ in
squared norm. By Eq.~\eqref{eq:uniform-complexity},
$
\Gamma_{C,R}
=
\widetilde{\mathcal O}\bigl(r(m+n)\bigr).
$
At a fixed confidence level,
applying \citet{lei2026towards} bound to the full matrix $W=BA\in\mathbb R^{m\times n}$ gives
\[
\begin{aligned}
&\|\nabla J(B,A)-\nabla J_S(B,A)\|_F\\
&= \widetilde{\mathcal O}\Bigg(
\sqrt{\frac{mn}{N}
      \left(\frac{C}{N}\sum_{i=1}^N
      \|\nabla f(BA;z_i)\|_F^2\right)}\\
&\qquad\qquad+\sqrt C(b+LR)\frac{mn}{N}\Bigg).
\end{aligned}
\]
By comparison, Theorem~\ref{thm:uniform-convergence} gives
\[
\begin{aligned}
&\|\nabla J(B,A)-\nabla J_S(B,A)\|_F=\\
&
\widetilde{\mathcal O}\!\left(
\sqrt{\frac{r(m+n)}{N}\,V_S(B,A)}\right.\left.+
\sqrt C(b+LR)\frac{r(m+n)}{N}
\right).
\end{aligned}
\]
In the leading term,
firstly, $mn$ is replaced by $r(m+n)$
under the square root. Second, the leading term uses the actual empirical second
moment $V_S(B,A)$ of the factor gradients. Indeed, by Eq.~\eqref{eq:compare-unifom},
\[
V_S(B,A)\le
\frac{C}{N}\sum_{i=1}^N\|\nabla f(BA;z_i)\|_F^2.    
\]
\end{remark}

\subsection{Optimization Analysis}\label{sec:optimization}
From  Assumption~\ref{ass:smoothness},
we know
\begin{equation}\label{smoothness-1}
  F_S(W)\leq F_S(V)+\langle\nabla F_S(V),W-V\rangle+\frac{L}{2}\|W-V\|_F^2,
\end{equation}
for all $W,V\in\rbb^{m\times n}$,
and the self-bounding property~\citep{srebro2010optimistic}:
\begin{equation*}
\|\nabla F_S(W)\|_F^2\le 2LF_S(W),\quad\forall W\in \rbb^{m\times n}.
\end{equation*}

Given an arbitrary dataset $S$ and $t \in [T]$, define $g_t := \nabla f(B_t A_t; z_{i_t})$ and $G_t := \nabla F_S(B_t A_t)$. Additionally, define
$$
M_t := b + L\|B_t A_t\|_F,$$
and 
$$H_t := M_t + L\left(1+\frac{\eta_t M_t}{2}\right)^2\left(\|A_t\|_2^2 + \|B_t\|_2^2\right).
$$
$H_t$ will control the second-order remainder when we expand Eq.~\eqref{smoothness-1} with simultaneous update of two low-rank factors. We now establish the high-probability optimization error bound.

\begin{lemma}\label{lem:SGD-weighted-gradient-fatcor-growth}
Fix an arbitrary sample set $S$. Under Assumptions~\ref{ass:smoothness} and~\ref{ass:variance}, fix $T \in \nbb$ and $\delta \in (0,1)$. Define $C_0 = 1+ f_0+\|A_1\|_2^2 +\|B_1\|_2^2$, and
suppose the deterministic $\eta_t$ satisfies
\begin{equation}\label{eq:eta_t}
0\le\eta_t \le \frac{1}{64((b+8L\sqrt{r}C_0)^2+2\sigma^2)T^{\frac{3}{4}}\log{(4T/\delta)}}.
\end{equation}
Then, with probability at least $1-\delta$ over the SGD iterates, the following
inequalities hold simultaneously:
\begin{gather}
\emph{weighted gradient bound:}\;\sum_{t=1}^{T}\eta_t
\|\nabla J_S(B_t, A_t)\|_F^2
\le 4 C_0 \label{eq:SGD-weighted-gradient}\\
\begin{aligned}
\emph{low-rank factors growth bound:}
&\max_{1\le t\le T+1}\left(\|A_t\|_2^2+\|B_t\|_2^2\right)\\
&\le 2(\|A_1\|_2^2+\|B_1\|_2^2)+T^{\frac{1}{4}}\\
&:=C.
\end{aligned} \label{eq:weighted-factor-conclusion}
\end{gather}
\end{lemma}
Eq.~\eqref{eq:weighted-factor-conclusion} shows a control on $
\|A_t\|_2^2+\|B_t\|_2^2$ over the training trajectory by the training horizon and initialization, which allows us to apply the uniform convergence of gradients established in Theorem~\ref{thm:uniform-convergence} and to control the variance of stochastic gradients. 

\noindent\emph{Proof sketch.}
Lemma~\ref{lem:SGD-one-step-descent} establishes a one-step bound on the empirical risk, which Lemma~\ref{lem:SGD-martingale-decomp} then expresses through a martingale decomposition.
We introduce $I_t=\ibb\{\|A_t\|_2^2+\|B_t\|_2^2\le C\}$ to localize the martingale increments and use the factor bound on $\{I_t=1\}$ to control their magnitudes and conditional variances.
Intersecting the resulting concentration events gives a single high-probability event on which we prove by induction that $I_t=1$ throughout the trajectory.
This establishes the factor bound, and the weighted gradient bound follows by summing the one-step descent inequality over $t=1,\ldots,T$.

\begin{theorem}[General convergence of LoRA SGD]
\label{thm:SGD-general}
Fix the horizon $T \in \nbb$ and $\delta\in (0,1)$. Under the setting of Lemma~\ref{lem:SGD-weighted-gradient-fatcor-growth}, choose
\begin{equation}\label{eq:eta_t-SGD-general}
 \eta_t = \frac{1}{64\bigl((b+8L\sqrt r\,C_0)^2+2\sigma^2\bigr)
T^{\frac{3}{4}}\log(\frac{4T}{\delta})}.
\end{equation}
Then, with probability at least
$1-\delta$ over the SGD iterates, the following inequality holds:
\begin{equation}\label{eq:SGD-general-convergence}
\frac{1}{T}\sum_{t=1}^T\|\nabla J_S(B_t, A_t)\|_F^2\lesssim \frac{C_0(b^2+rL^2C_0^2+\sigma^2)\log{(\frac{4T}{\delta})}}{T^{\frac{1}{4}}}.
\end{equation}
\end{theorem}

\begin{figure}[htbp]
    \centering
    \includegraphics[width=\linewidth]
    {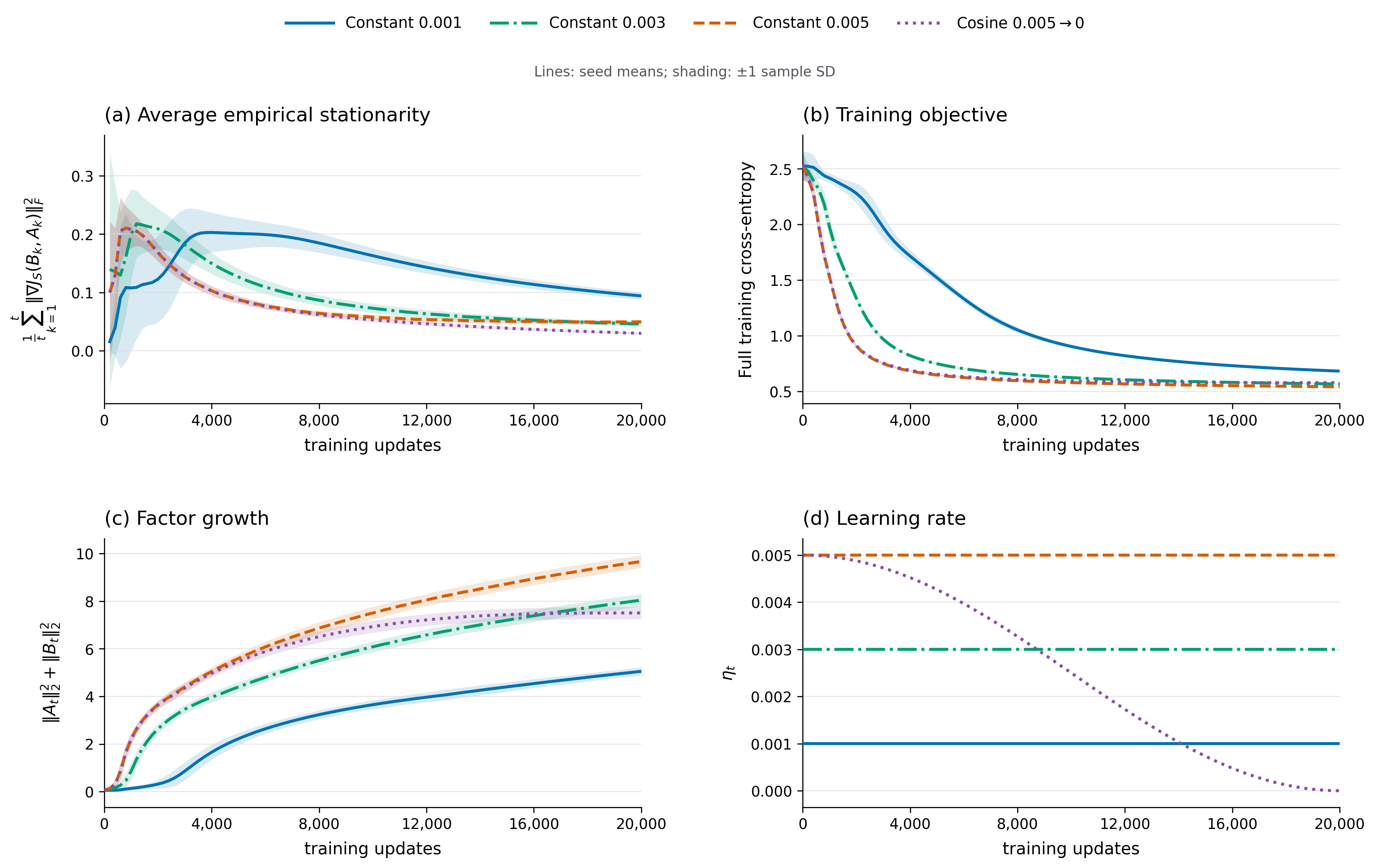}
    \caption{Training trajectories of rank-$4$ LoRA-SGD
    for logistic regression on fixed ResNet-18 features
    of CIFAR-10 under four learning-rate schedules:
    (a) the average squared empirical
    factor-gradient norm;
    (b) full-training cross-entropy;
    (c) the sum of the squared spectral norms of the
    low-rank factors;
    (d) the applied step sizes.
     Curves show means across five paired
    seeds, with shaded bands indicating $\pm$ one sample
    standard deviation.}
    \label{fig:exp1-training}
\end{figure}

\subsubsection{Faster rate}
The general convergence analysis allows the low-rank factors to grow
with the iteration horizon.
To obtain a faster rate, we seek bounds on the low-rank factors growth bound ($C$ in Eq.~\eqref{eq:weighted-factor-conclusion}) that is independent of the horizon $T$.
We therefore impose the following bounded-sublevel-set condition, which is widely used in the analysis of low-rank matrix optimization \citep{rebjock2026optimization, olikier2025gauss,levin2023finding}.

\begin{assumption}\label{ass:sublevel}
Assume  there exists some $\kappa>0$ such that, for $\rho$-almost every $z\in \mathcal Z $,
\[
\sup_{\{(B,A) \in \mathbb{R}^{m \times r}\times\mathbb{R}^{r \times n} \,:\, f(BA; z) \le f(B_1 A_1; z)\}} \|BA\|_2 \le \kappa.
\]
\end{assumption}

Assumption~\ref{ass:sublevel} holds naturally whenever the non-negative sample loss incorporates explicit norm control, such as Frobenius regularization $f(W; z) = \ell(W_0 + W; z) + \frac{\lambda}{2}\Vert{}W\Vert{}_F^2$ with $\lambda > 0$ (giving $\kappa = \sqrt{2f_0/\lambda}$ when $B_1 = 0$). 

Recent studies on the asymmetric low-rank matrix factorization problem consider the balancedness
of update factors $\|A^t (A^t)^\top-(B^t)^\top B^t\|_2$ playing an important role as a regularizer, which guarantees GD finds the solution \citep{ge2017no,tu2016low}. The work~\citep{du2018algorithmic} considers the un-regularized problem trained by gradient descent;
it automatically preserves the balancedness of two low-rank factors with convergence.
The following lemma explains controlling the balance of low-rank matrices and Assumption~\ref{ass:sublevel} is sufficient for bounding the low-rank matrices' growth.
\begin{lemma}\label{lem:factor-decomposition}
 Let $B\in \rbb^{m \times r}$ and $A\in \rbb^{r \times n}$, then
 \[
 \|A\|_2^2 + \|B\|_2^2\le 2(\|BA\|_2 +\|AA^\top - B^\top B\|_2)
 \]
\end{lemma}

We now quantify the expected loss gap $\epsilon$ used for the theorem. Consider the spectral-norm boundary
\[
\begin{aligned}
\mathcal K
&=\{BA:\|BA\|_2=\kappa+1,\ B\in\rbb^{m\times r},\
A\in\rbb^{r\times n}\}\\
&=\{W\in\rbb^{m\times n}:\operatorname{rank}(W)\le r,\
\|W\|_2=\kappa+1\}.
\end{aligned}
\]
This set is closed and bounded, since every $W\in\mathcal K$
satisfies $\|W\|_F\le\sqrt r(\kappa+1)$.
By Assumption~\ref{ass:sublevel}, for almost every $z$,
$f(W;z)>f(B_1A_1;z)$ for every $W\in\mathcal K$.
For each such $z$, compactness and continuity give a minimizer
$W^\star\in\mathcal K$ such that
\begin{equation}\label{eq:loss_gap}
\begin{aligned}
\epsilon(z)
&:=\min_{W\in\mathcal K}
\bigl(f(W;z)-f(B_1A_1;z)\bigr)\\
&=f(W^\star;z)-f(B_1A_1;z)>0.
\end{aligned}
\end{equation}

\begin{lemma}[Positive loss gap on the spectral-norm boundary]\label{lem:loss-gap}
Fix $R=\sqrt{r}(\kappa+1)$ and
define $\epsilon := \frac{1}{2}\ebb_{z}[\epsilon(z)]$. Then $0< \epsilon(z)\le 2R(b+LR)$ almost surely and $0< \epsilon\le R(b+LR)$.
\end{lemma}

\begin{theorem}[Faster Optimization Convergence Rates]\label{thm:SGD-faster}
Suppose Assumptions~\ref{ass:smoothness}, \ref{ass:variance},
and~\ref{ass:sublevel} hold. Fix $T\ge1$ and $\delta\in(0,1)$. Set $C= 2(\kappa+\|A_1 A_1^\top-B_1^\top B_1\|_2+2)$ and $R = \sqrt{r}(\kappa+1)$. For $\epsilon$ defined in Lemma~\ref{lem:loss-gap}, suppose $N \ge \frac{2R^2(b+LR)^2}{\epsilon^2}\log{(2/\delta)}$,
choose $\eta_0>0$  by $$\eta_0 C\bigl([b+L\sqrt r\,(\kappa+1)]^2+\sigma^2\bigr)
<\min\{1/16,\epsilon/3\}$$ and set
\begin{equation}\label{eq:eta_t_fast}
\eta_t=\frac{\eta_0}{\sqrt{T}\log(4/\delta)},
\qquad t=1,\ldots,T.
\end{equation}
Then,
with probability at least $1-\delta$ over $S$ and SGD iterates,
\[
\frac{1}{T}\sum_{t=1}^{T}
\|\nabla J_S(B_t, A_t)\|_F^2
\le
\frac{(f_0+3/16)\log(4/\delta)}
{\eta_0\sqrt{T}}.
\]
\end{theorem}
\begin{remark}[Comparison with existing convergence guarantees]
For simultaneous LoRA-GD, \citet{mu2025convergence} establish an
$\mathcal O(1/\log T)$ bound on the minimum squared factor-gradient
norm over $T$ iterations. \citet{wang2026convergence} improve this
bound to $\mathcal O(T^{-1/2})$. In the stochastic setting, they
construct a finite-variance gradient oracle for which ordinary
LoRA-SGD has an infinite expected factor-gradient norm. They also
analyze two modified algorithms, LoRA-NSGDM and LoRA-STORM, and
obtain rates of $\mathcal O(T^{-1/8})$ and $\mathcal O(T^{-1/6})$,
respectively, for the expected factor-gradient norm.

For ordinary LoRA-SGD, \citet{anonymous2027convergence} provide the
closest comparison. Under generalized smoothness and finite-variance
noise, they bound the average squared factor-gradient norm by
$\mathcal O\bigl((\delta T)^{-1/4}+(\delta T)^{-1/2}\bigr)$ with
probability at least $1-\delta$. These prior analyses consider
objectives in the expectation setting. In the finite-sum setting,
Theorem~\ref{thm:SGD-general} gives an
$\mathcal O(T^{-1/4}\log(4T/\delta))$ bound on the average squared
empirical factor-gradient norm. Thus, under our samplewise smoothness
assumptions, our bound retains the leading $T^{-1/4}$ dependence up
to a logarithmic factor and improves the dependence on $1/\delta$
from polynomial to logarithmic. 
Under the additional condition in Assumption~\ref{ass:sublevel},
Theorem~\ref{thm:SGD-faster} shows that the average squared empirical
factor-gradient norm decays at the faster rate of
$\mathcal O(T^{-1/2}\log(4/\delta))$ with probability at least
$1-\delta$ over both the training sample $S$ and the stochastic
updates, matching the rate for standard SGD at fixed confidence \citep{liu2023high}. In the next subsection, we extend our high-probability
analysis to population stationarity.
\end{remark}

\subsection{Population Stationarity Guarantees}
We combine the previous discussion on uniform convergence of gradients and the convergence analysis of LoRA-SGD to develop guarantees on the stationarity of population risk. 
For any deterministic $C, R>0$, recall $\Gamma_{C,R}$ is defined in Eq.~\eqref{eq:uniform-complexity}.
\begin{theorem}[High-probability population stationarity]\label{thm:excess_risk}
Under Assumptions~\ref{ass:smoothness} and \ref{ass:variance},  fix the horizon $T \in \nbb$ and $ \delta\in (0,1)$.  Generate the iterates $\{(B_t, A_t)\}_{t=1}^{T}$ by Eq.~\eqref{LoRA-SGD}. Set $C_0 = 1+f_0+\|A_1\|_2^2+\|B_1\|_2^2$, $C=2(\|A_1\|_2^2+\|B_1\|_2^2)+T^{\frac{1}{4}}$ and $R = \sqrt{r}C/2$. Suppose $\eta_t$ is chosen in Eq.~\eqref{eq:eta_t-SGD-general} with $\delta$ replaced by $\delta/2$. Then, with probability at least $1-\delta$ over $S$ and SGD iterates, 
\begin{equation}\label{eq:excess-risk}
\begin{aligned}
&\frac{1}{T} \sum_{t=1}^T \|\nabla J(B_t, A_t)\|_F^2 \lesssim \left( 1+\frac{\Gamma_{C,R} + \log{(8/\delta)}}{N} \right) \\
&\frac{C_0 \bigl[(b + 8L\sqrt{r}C_0)^2 + 2\sigma^2\bigr]\log(8T/\delta)}{T^{\frac{1}{4}}}+ \frac{C\sigma^2}{N} \big(\Gamma_{C,R}  \\
&\quad + \log{(8/\delta)}\big) + \frac{C(b + LR)^2}{N^2} \big(\Gamma_{C,R} + \log{(8/\delta)}\big)^2.
\end{aligned}
\end{equation}
\end{theorem}

If we further assume Assumption~\ref{ass:sublevel}, combining Theorem~\ref{thm:SGD-faster} with Theorem~\ref{thm:uniform-convergence} yields the following theorem.
\begin{theorem}[Population stationarity under the bounded-sublevel-set condition]
\label{thm:excess_risk_faster}
Suppose Assumptions~\ref{ass:smoothness}, \ref{ass:variance},
and~\ref{ass:sublevel} hold.
Let $T\in\nbb$ and $\delta\in(0,1)$. Under the setting of Theorem~\ref{thm:SGD-faster},
suppose
$
N\ge
\frac{2R^2(b+LR)^2}{\epsilon^2}\log\frac4\delta,
$
and $\eta_t$ is chosen in Eq.~\eqref{eq:eta_t_fast} with $\delta$ replaced by $\delta/2$.
Then, with probability at least $1-\delta$ over $S$ and SGD iterates,
\begin{equation}\label{eq:excess-risk-faster}
\begin{aligned}
&\frac1T\sum_{t=1}^T\|\nabla J(B_t,A_t)\|_F^2
\lesssim \left(1+\frac{\Gamma_{C,R}+\log(8/\delta)}{N}\right)\\
&\frac{\bigl(f_0+3/16\bigr)\log(8/\delta)}{\eta_0\sqrt T}+\frac{C\sigma^2}{N}
\left(\Gamma_{C,R}+\log\frac8\delta\right)\\
&\quad+
\frac{C(b+LR)^2}{N^2}\left(\Gamma_{C,R}+\log\frac8\delta\right)^2.
\end{aligned}
\end{equation}
\end{theorem}

\begin{remark}
We compare our bounds on the average squared population
factor-gradient norm with the population-gradient bounds for vanilla
SGD established by \citet{lei2026towards}. We fix the initialization matrices $A_1$ and $B_1$.
\begin{itemize}
    \item Under Theorem~\ref{thm:excess_risk}, $C_0 = 1+f_0+\|A_1\|_2^2+\|B_1\|_2^2$, $C=2(\|A_1\|_2^2+\|B_1\|_2^2)+T^{1/4}$ and $R =\sqrt{r}C/2$. For $N\ge r(m+n)$, choose
    $T\asymp \bigl(N/(r(m+n))\bigr)^2$ in
    Eq.~\eqref{eq:excess-risk}. Then 
    $T^{-1/4}\asymp \sqrt{\frac{r(m+n)}{N}}$ and $
    C\le 2C_0T^{1/4}
    \lesssim C_0\sqrt{\frac{N}{r(m+n)}}.$
By Eq.~\eqref{eq:uniform-complexity},
$
\Gamma_{C,R}
=
\widetilde{\mathcal O}\bigl(r(m+n)\bigr)$.
Consequently, the first term on the right-hand side of
Eq.~\eqref{eq:excess-risk} is 
$
\widetilde O\!\big(
C_0(b^2+rL^2C_0^2+\sigma^2)
\sqrt{\frac{r(m+n)}{N}}
\big).
$
For the remaining two terms, the above bounds imply
$
C\sigma^2\frac{r(m+n)}{N}
\lesssim
C_0\sigma^2\sqrt{\frac{r(m+n)}{N}},
$
and
\begin{align*}
&\frac{C(b+LR)^2r^2(m+n)^2}{N^2}\\
&\lesssim
\bigl(b^2C+rL^2C^3\bigr)
\left(\frac{r(m+n)}{N}\right)^2 \\
&\lesssim
C_0(b^2+rL^2C_0^2)
\sqrt{\frac{r(m+n)}{N}}.
\end{align*}
Combining these estimates and suppressing logarithmic factors yields
\begin{align*}
&\frac1T\sum_{t=1}^T\|\nabla J(B_t,A_t)\|_F^2\\
&=\widetilde{\mathcal O}\left(
C_0(b^2+rL^2C_0^2+\sigma^2)
\sqrt{\frac{r(m+n)}{N}}
\right)\\
&=\widetilde{\mathcal O}\left(
r^{3/2}\sqrt{\frac{m+n}{N}}
\right).
\end{align*}

\item Under Theorem~\ref{thm:excess_risk_faster}, let
$C=2\bigl(\kappa+\|A_1A_1^\top-B_1^\top B_1\|_2+2\bigr)$ and
$R=\sqrt{r}(\kappa+1)$. For
\[
N \ge \max\left\{
    r^2(m+n),\,
    \frac{2R^2(b+LR)^2}{\epsilon^2}\log(4/\delta)
\right\},
\]
choose
$
T \asymp
\left(\frac{N}{(m+n)\min\{1,\epsilon\}}\right)^2,
$ 
and 
$
\eta_0=
\frac{\min\{1/16,\epsilon/3\}}
     {2C\bigl((b+LR)^2+\sigma^2\bigr)}.
$
The longer training horizon compensates for the dependence of $\eta_0$
on $\epsilon$, giving
$
\frac{1}{\eta_0\sqrt{T}}
\lesssim C\bigl((b+LR)^2+\sigma^2\bigr)\frac{m+n}{N}.
$
Substituting these choices into Eq.~\eqref{eq:excess-risk-faster}
yields
\[
\begin{aligned}
&\frac{1}{T}\sum_{t=1}^{T}\bigl\|\nabla J(B_t,A_t)\bigr\|_F^2\\
&=
\widetilde{\mathcal O}\!\left(
    C(1+f_0)
    \left[\frac{b^2}{r}+L^2(\kappa+1)^2+\sigma^2\right]
    \frac{r(m+n)}{N}
\right)\\
&=
\widetilde{\mathcal O}\!\left(\frac{r(m+n)}{N}\right).
\end{aligned}
\]
\item 
For comparison, \citet[Theorem~7]{lei2026towards} analyzes vanilla
SGD on the full matrix $W\in\mathbb R^{m\times n}$. Choosing
$T\asymp N^2/(L^2(mn)^2)$
gives
\[
\frac1T\sum_{t=1}^T\|\nabla F(W_t)\|_F^2
=
\widetilde{\mathcal O}\Big(
L^2(\sigma^2+G_0^2)\frac{mn}{N}
\Big),
\]
where $G_0$ is the constant such that $\sqrt{\eta_t}\|\nabla f(W_t;z)\|_F\le G_0$.
\end{itemize}
These bounds highlight how the parameterization  affects the population stationarity. At their suitable
training horizons, vanilla SGD achieves a 
$\widetilde{\mathcal O}(mn/N)$ rate, while
Theorem~\ref{thm:excess_risk} gives a
$\widetilde{\mathcal O}\bigl(r^{3/2}\sqrt{(m+n)/N}\bigr)$ bound for LoRA-SGD.
Thus, in the general case, the LoRA bound scales with
$r^{3/2}\sqrt{m+n}$ in trainable dimension and with $N^{-1/2}$ in sample size.
Under the additional Assumption~\ref{ass:sublevel},
Theorem~\ref{thm:excess_risk_faster} improves the bound  to $\widetilde{\mathcal O}\bigl(r(m+n)/N\bigr)$.
Thus,  LoRA-SGD matches the $N^{-1}$ sample-size
dependence of vanilla SGD, while the dimension term reflects the $r(m+n)$
trainable entries of the two LoRA factors, compared with $mn$ for the full
weight matrix.
\end{remark}

\paragraph{Empirical Illustration} Figure~\ref{fig:exp1-training} illustrates simultaneous LoRA-SGD trajectories on CIFAR-10 features, showing controlled factor growth $\Vert{}A_t\Vert{}_2^2 + \Vert{}B_t\Vert{}_2^2$ and the decay of average squared empirical factor-gradient norms following initial factor warmup from $B_1 = 0$. Additional experiments on held-out stationarity, stochastic factor-gradient noise amplification in ViT-B/16 fine-tuning, and norm-penalized RoBERTa fine-tuning under Assumption~\ref{ass:sublevel} are provided in the appendix.

\section{Conclusion and Future Directions}

We established high-probability bounds for simultaneous LoRA-SGD with
logarithmic dependence on the inverse failure probability. The average
squared empirical factor-gradient norm decays at rate
$\widetilde{\mathcal O}(T^{-1/4})$ without assuming bounded factors. Our uniform
convergence analysis captures the $r(m+n)$ trainable parameters of
LoRA rather than the ambient dimension $mn$. For a suitable training horizon, the average squared population
factor-gradient norm decays at the rate of 
$\widetilde{\mathcal O}(r^{3/2}\sqrt{(m+n)/N})$ in the general case and $\widetilde{\mathcal O}\bigl(r(m+n)/N\bigr)$ under the additional bounded-sublevel-set condition. The empirical section illustrates the factor growth and the evolution of empirical and held-out factor gradients.

A further direction is to extend the analysis to differentially private
LoRA-SGD. Clipping the factor gradients of individual samples can bias
the update, while adding noise to the two factors perturbs the balance
used in our proof. Bounding both effects could clarify how the privacy
budget and the rank $r$ enter the population-gradient guarantee. In
particular, it would allow us to determine whether perturbing
$r(m+n)$ trainable parameters reduces the contribution of privacy noise
relative to full fine-tuning at the same privacy level.

Another natural direction is to extend our high-probability analysis to LoRA-SGD variants incorporating momentum, variance reduction, or asymmetric factor step sizes. Momentum accumulates past factor gradients, coupling stochastic noise across steps and perturbing factor balance. Bounding both effects could show whether these variants improve convergence rates while preserving the $r(m+n)$ parameter efficiency.

\section*{AI Use Statement}

Large language models were used solely for language polishing and proofreading during manuscript preparation. All theoretical formulations, proofs, experimental implementations, and analyses were developed and verified by the authors.

\section*{Impact Statement}
This paper presents work whose goal is to advance the field of Machine
Learning. There are many potential societal consequences of our work, none
which we feel must be specifically highlighted here.

\nocite{langley00}

\bibliography{example_paper}
\bibliographystyle{icml2027}

\newpage
\appendix
\onecolumn

\section{Proof of Uniform Convergence}\label{sec:proof-unif-conv}
 The following definition from \citep{bartlett2002rademacher} serves as the classical tool for quantifying a function space's ability to correlate with Rademacher random variables.

\begin{definition}[Rademacher Complexity]
Let $\mathcal{F}$ be a class of real-valued functions defined on a space $\mathcal{Z}$, and let
$S=\{ z_i\}_{i=1}^N \subseteq \mathcal{Z}$ be a sample of size $N$. The \textit{empirical Rademacher complexity} of $\mathcal{F}$ with respect to $S$ is defined as
\[
\rad_S(\mathcal{F})
\coloneqq
\mathbb{E}_{\epsilon}\left[
\sup_{f\in\mathcal{F}}
\frac{1}{N}\sum_{i=1}^N \epsilon_i f(z_i)
\right],
\]
where $\epsilon=(\epsilon_1,\dots,\epsilon_N)$ are independent Rademacher random variables, each taking values in $\{-1,+1\}$ with equal probability.
\end{definition}

\begin{definition}[Covering number]\label{def:Covering}
Let $\mathcal G$ be a space equipped with a metric or a pseudometric $d$. For any set $\mathcal F\subseteq \mathcal G$ and $\epsilon>0$, a set $\mathcal F'\subset \mathcal F$ is called an $\epsilon$-cover of $\mathcal F$ if for every $f \in \mathcal F$  we can find some $f' \in \mathcal F'$ satisfying $d(f,f')\le \epsilon$. The covering number $\mathcal N(\epsilon,\mathcal F, d)$ is the cardinality of the minimal $\epsilon$-cover of $\mathcal F$:
\[
\mathcal N(\epsilon, \mathcal F, d):= \min\big\{|\mathcal F'|: \text{$\mathcal F'$ is an $\epsilon$-cover of $\mathcal F$}\big\}.
\]
\end{definition}

The following lemma gives an estimate on the covering number of a Euclidean ball.
\begin{lemma}[\citep{pisier1999volume}]\label{lem:cover-Euclidean}
Let $B_r=\{\bm x\in \rbb^d:\|\bm x\|_2\le r\} $ denote the Euclidean ball with radius $r$. For every $0< \epsilon\le r$, $\log{\mathcal N(\epsilon, B_r, \|\cdot\|)}\le d\log{(3r/\epsilon)}$.
\end{lemma}

Dudley's entropy integral provides the bridge connecting the Rademacher complexity and covering number. We use the version that can be found in \citep{lei2026towards,srebro2010optimistic}.

\begin{lemma}[Dudley's entropy integral]\label{lem:Dudley}
Let $\mathcal F= \{f: \mathcal Z\mapsto\rbb\} $ be a function class with $\sup_{f\in \mathcal F}d_S(f,0)\le D$ and $S = \{ z_1, \ldots, z_N\}$, where $d_S$ is a pseudometric on $\mathcal F$ measuring the empirical distance at $S$:
\[
d_S(f, g):=\left(\frac{1}{N}\sum_{i=1}^N(f( z_i)-g(z_i))^2\right)^{\frac{1}{2}}.
\]
Then, we have
\[
\rad_S(\mathcal F)\le \inf_{0\le a\le D}\bigg\{4a +12 \int_{a}^D\sqrt{\frac{\log \mathcal N(r,\mathcal F, d_S)}{N}}dr\bigg\}.
\]
\end{lemma}

The following lemma gives a Bernstein inequality for random variables taking values in a Hilbert space.

\begin{lemma}[\cite{smale2007learning}]\label{lem:Bernstein-Hilbert}
Let $H$ be a Hilbert space with the norm $\|\cdot\|$ and let $\xi$ be a random variable with values in $H$. Assume $\|\xi\| \le M < \infty$ almost surely. Denote $\sigma^2(\xi) = \mathbb{E}[\|\xi\|^2]$. Let $\{\xi_i\}_{i=1}^n$ be $n$ independent draws of $\xi$. Then, for any $\delta \in (0, 1)$, with probability at least $1 - \delta$ we have
\[
\left\|\frac{1}{n}\sum_{i=1}^n(\xi_i - \mathbb{E}[\xi_i])\right\| \le \frac{2M\log(2/\delta)}{n} + \left(\frac{2\sigma^2(\xi)\log(2/\delta)}{n}\right)^{\frac{1}{2}}.
\]
\end{lemma}

\begin{lemma}[\citep{lei2026towards}]\label{lem:int-log}
Let $0<b \le a$. Then
$
\int_0^b \log^{\frac{1}{2}}(a/\epsilon)\mathrm{d}\epsilon \le b \log^{\frac{1}{2}}(a/b) + 2^{-1}b\sqrt{\pi}.
$
\end{lemma}

\begin{definition}[Sub-root function]
We say $\phi \colon [0,\infty) \mapsto [0,\infty]$ is a sub-root function if it is non-decreasing, not identically zero and $u \mapsto \phi(u)/\sqrt{u}$ is non-increasing. The fixed point of $\phi$ is the unique positive point $u^\star$ such that $\phi(u^\star) = u^\star$.
\end{definition}

The following lemma studies the Rademacher complexity over an empirically bounded functional class.

\begin{lemma}[\citep{lei2026towards}]\label{lem:local-rademacher}
Let $\mathcal{F}$ be a class of functions that map $\mathcal{Z}$ to $[0, \tilde b]$. Let $\phi_N$ be a sub-root function such that
\[
\mathbb{E}_\epsilon \left[ \sup_{f \in \mathcal{F} : \frac{1}{N}\sum_{i=1}^N f(z_i) \le u} \frac{1}{N}\sum_{i=1}^N \epsilon_i f(z_i) \right] \le \phi_N(u),
\]
where $\epsilon_i$ are Rademacher variables. Define $u_N^\star$ as the solution of the equation $\phi_N(u) = u$, and denote $u_0 = \tilde b(x + 6\log\log N)/N$. Then for any $x > 0$, with probability at least $1 - 2\exp(-x)$, the following inequalities hold simultaneously for all $f \in \mathcal{F}$
\begin{align}
\frac{1}{N}\sum_{i=1}^N f(z_i) &\le 2\mathbb{E}_z[f(z)] + 108u_N^\star + 20u_0 + 38\sqrt{u_0 u_N^\star}, \label{eq:local-rad-empirical-bound}\\
\mathbb{E}_z[f(z)] &\le \frac{2}{N}\sum_{i=1}^Nf(z_i) + 106u_N^\star + 48u_0.\label{eq:local-rad-population-bound}
\end{align}
\end{lemma}

\begin{lemma}\label{lem:H_CR}
For every $(B, A), (B', A') \in \mathcal H_{C, R}$, we have
\begin{equation}\label{eq:h_bound}
\|h_{B, A}(z)\|_F \le \sqrt{C}(b+LR), \quad \|h_{B,A}(z)-h_{B', A'}(z)\|_F\le (b+LR+LC)\|(B, A)-(B',A')\|_F.
\end{equation}
Moreover, for $0< \epsilon\le 2\sqrt{rC}$, there holds
\[
\log{\mathcal N(\epsilon, \mathcal H_{C, R}, \|\cdot\|_F)}\le r(m+n)\log\Big(\frac{6\sqrt{rC}}{\epsilon}\Big).
\]
\end{lemma}

\begin{proof}
By smoothness, for any $ z\in \mathcal Z$
\begin{equation}\label{eq:grad_f}
\|\nabla f(BA,z)\|_F \le \|\nabla f(0;z)\|_F + L\|BA\|_F\le b +LR.
\end{equation}
Consequently, we get
\[
\begin{aligned}
\|h_{B,A}(z)\|_F^2 &= \|B^\top \nabla f(BA; z)\|_F^2 + \|\nabla f(BA; z)A^\top\|_F^2 \\
&\le (\|B\|_2^2 + \|A\|_2^2)\|\nabla f(BA;z)\|_F^2\le C(b + LR)^2,
\end{aligned}
\]
where we have used $\|B_1B_2\|_F\leq \|B_1\|_2\|B_2\|_F$. 
Observe that
\[
BA - B'A' = \frac{B + B'}{2}(A - A') + (B - B')\frac{A + A'}{2}.
\]
Therefore, by triangle and Cauchy--Schwarz inequality,
\begin{equation}\label{eq:sum-difference}
\begin{aligned}
\|BA - B'A'\|_F &\le \left\|\frac{B + B'}{2}\right\|_2 \|A - A'\|_F + \left\|\frac{A + A'}{2}\right\|_2 \|B - B'\|_F \\
&\le \left( \left\|\frac{B + B'}{2}\right\|_2^2 + \left\|\frac{A + A'}{2}\right\|_2^2 \right)^{\frac{1}{2}} \|(B, A) - (B', A')\|_F \\
&\le \sqrt{C} \|(B, A) - (B', A')\|_F.
\end{aligned}
\end{equation}
The last step follows from
\[
\left\|\frac{B + B'}{2}\right\|_2^2 + \left\|\frac{A + A'}{2}\right\|_2^2 \le \frac{\|B\|_2^2 + \|B'\|_2^2 + \|A\|_2^2 + \|A'\|_2^2}{2} \le C.
\]
Now denote $X_1 = (B - B')^\top \nabla f(BA; z)$, $X_2 = \nabla f(BA; z)(A - A')^\top$; $Y_1 =B'^\top (\nabla f(BA; z) - \nabla f(B'A'; z))$, $Y_2= (\nabla f(BA; z) - \nabla f(B'A'; z))A'^\top$.
From definition
\[
\|X_1\|_F^2\le \|B-B'\|_F^2 \|\nabla f(BA;z)\|_F^2,\quad  \|X_2\|_F^2\le \|A-A'\|_F^2 \|\nabla f(BA;z)\|_F^2.
\]
Thus
\[
\begin{aligned}
(\|X_1\|_F^2 + \|X_2\|_F^2)^{\frac{1}{2}} &\le \left(\|\nabla f(BA; z)\|_F^2 \left(\|B - B'\|_F^2 + \|A - A'\|_F^2\right)\right)^{\frac{1}{2}} \\
&\le (b+LR) \|(B, A) - (B', A')\|_F,
\end{aligned}
\]
where we have used Eq.~\eqref{eq:grad_f}.
Similarly,
\[
\|Y_1\|_F^2 \le \|B'\|_2^2 \|\nabla f(BA; z) - \nabla f(B'A'; z)\|_F^2,\quad
\|Y_2\|_F^2 \le \|A'\|_2^2 \|\nabla f(BA; z) - \nabla f(B'A'; z)\|_F^2.
\]
Therefore,
\[
(\|Y_1\|_F^2 + \|Y_2\|_F^2)^{\frac{1}{2}} \le (\|B'\|_2^2 + \|A'\|_2^2)^{\frac{1}{2}} \|\nabla f(BA; z) - \nabla f(B'A'; z)\|_F\le \sqrt{C}L\|BA-B'A'\|_F,
\]
where we have used the $L$-smoothness of $f$ in the last inequality.
Applying the triangle inequality in the product space gives
\[
\begin{aligned}
&(\|X_1 + Y_1\|_F^2 + \|X_2 + Y_2\|_F^2)^{\frac{1}{2}}= \|(X_1, X_2) + (Y_1, Y_2)\|_F \\
&\le \|(X_1, X_2)\|_F + \|(Y_1, Y_2)\|_F= (\|X_1\|_F^2 + \|X_2\|_F^2)^{\frac{1}{2}} + (\|Y_1\|_F^2 + \|Y_2\|_F^2)^{\frac{1}{2}}\\
&\le (b+LR) \|(B, A) - (B', A')\|_F+\sqrt{C}L\|BA-B'A'\|_F\\
&\le (b+LR+LC)\|(B, A) - (B', A')\|_F.
\end{aligned}
\]
The last inequality uses Eq.~\eqref{eq:sum-difference}.
Expanding the two components yields
\[
B^\top \nabla f(BA; z) - B'^\top \nabla f(B'A'; z) = X_1 +Y_1,\quad
\nabla f(BA; z)A^\top - \nabla f(B'A'; z)A'^\top = X_2+Y_2.
\]
It follows that
\[
\begin{aligned}
&\|h_{B,A}(z)-h_{B',A'}(z)\|_F\\
&=\Bigl(\|B^\top\nabla f(BA;z)-B'^\top\nabla f(B'A';z)\|_F^2+\|\nabla f(BA;z)A^\top-\nabla f(B'A';z)A'^\top\|_F^2\Bigr)^{\frac{1}{2}}\\
&=  (\|X_1 + Y_1\|_F^2 + \|X_2 + Y_2\|_F^2)^{\frac{1}{2}}\le (b+LR+LC)
\|(B,A)-(B',A')\|_F.
\end{aligned}
\]
This proves Eq.~\eqref{eq:h_bound}.

Vectorization identifies
$\rbb^{m\times r}\times\rbb^{r\times n}$, equipped with the
product Frobenius norm, isometrically with
$\rbb^{r(m+n)}$, equipped with the Euclidean norm.
For every $(B,A)\in\mathcal H_{C,R}$,
\[
\|(B,A)\|_F^2
=
\|B\|_F^2+\|A\|_F^2
\le
r\bigl(\|B\|_2^2+\|A\|_2^2\bigr)
\le rC.
\]
Thus, under this identification, $\mathcal H_{C,R}$ is
contained in the Euclidean ball
$B_{\sqrt{rC}}\subseteq\rbb^{r(m+n)}$ centered at the origin.

For $0<\epsilon\le 2\sqrt{rC}$, apply
Lemma~\ref{lem:cover-Euclidean} at scale $\epsilon/2$.
The ball $B_{\sqrt{rC}}$ admits an $\epsilon/2$-cover
with $M$ centers
$(\widetilde B^{(j)},\widetilde A^{(j)})$, $j\in[M]$,
such that
\[
\log M
\le
r(m+n)\log\Big(\frac{3\sqrt{rC}}{\epsilon/2}\Big)
=
r(m+n)\log\Big(\frac{6\sqrt{rC}}{\epsilon}\Big).
\]
These centers need not belong to $\mathcal H_{C,R}$.
For each covering ball that intersects $\mathcal H_{C,R}$,
choose a point $(B^{(j)},A^{(j)})$ in the intersection,
and let $\mathcal H'$ be the set of selected points.
Then $\mathcal H'\subseteq\mathcal H_{C,R}$ and
$|\mathcal H'|\le M$.

For any $(B,A)\in\mathcal H_{C,R}$, choose an original
covering ball containing it. The selected point in that
ball satisfies
\[
\begin{aligned}
\|(B,A)-(B^{(j)},A^{(j)})\|_F
&\le
\|(B,A)-(\widetilde B^{(j)},\widetilde A^{(j)})\|_F+
\|(\widetilde B^{(j)},\widetilde A^{(j)})
-(B^{(j)},A^{(j)})\|_F\\
&\le \frac{\epsilon}{2}+\frac{\epsilon}{2}
=\epsilon.
\end{aligned}
\]
Hence, $\mathcal H'$ is an $\epsilon$-cover of
$\mathcal H_{C,R}$ with centers in $\mathcal H_{C,R}$, and
\[
\log\mathcal N(\epsilon,\mathcal H_{C,R},\|\cdot\|_F)
\le
\log|\mathcal H'|
\le
r(m+n)\log\left(\frac{6\sqrt{rC}}{\epsilon}\right).
\]
This completes the proof.
\end{proof}

The following lemma shows that $V$ and $V_S$ can control each other with high probability. 
\begin{lemma}\label{lem:auxi-V}
For every $x>0$, with probability at least $1-2e^{-x}$, for any $(B, A) \in \mathcal H_{C,R}$
\begin{equation}\label{eq:auxi_V}
 \begin{aligned}
  V(B,A)-2V_S(B,A)\lesssim  \frac{C(b+LR)^2}{N}\bigg[r(m+n)\log{\bigg(12\sqrt{r}\big(1+\frac{LC}{b+LR}\big)\bigg)}+x+\log\log N\bigg],\\
  V_S(B,A)-2V(B,A)\lesssim  \frac{C(b+LR)^2}{N}\bigg[r(m+n)\log{\bigg(12\sqrt{r}\big(1+\frac{LC}{b+LR}\big)\bigg)}+x+\log\log N\bigg].
 \end{aligned}
\end{equation}
\end{lemma}

\begin{proof}
For $u>0$, define the scalar function class
\[
\mathcal Q_u
:=
\left\{
z\mapsto\|h_{B,A}(z)\|_F^2:
(B,A)\in\mathcal H_{C,R},\;
V_S(B,A)\le u
\right\}.
\]
For $q,q'\in\mathcal Q_u$, write
\[
q(z)=\|h_{B,A}(z)\|_F^2,
\qquad
q'(z)=\|h_{B',A'}(z)\|_F^2,
\]
and equip $\mathcal Q_u$ with the empirical pseudometric
\[
d_S(q,q')
:=
\left(
\frac1N\sum_{i=1}^N
\bigl(q(z_i)-q'(z_i)\bigr)^2
\right)^{1/2}.
\]
By the reverse triangle inequality and Eq.~\eqref{eq:h_bound}, we know
\begin{align*}
|q(z)-q'(z)|
&=
\big|
\|h_{B,A}(z)\|_F-\|h_{B',A'}(z)\|_F
\big|
\left(
\|h_{B,A}(z)\|_F+\|h_{B',A'}(z)\|_F
\right)\\
&\le
\|h_{B,A}(z)-h_{B',A'}(z)\|_F
\left(
\|h_{B,A}(z)\|_F+\|h_{B',A'}(z)\|_F
\right)\\
&\le
(b+LR+LC)\|(B,A)-(B',A')\|_F
\left(
\|h_{B,A}(z)\|_F+\|h_{B',A'}(z)\|_F
\right).
\end{align*}
Squaring and using $(a+b)^2\le2a^2+2b^2$ gives
\[
\bigl(q(z)-q'(z)\bigr)^2
\le
2(b+LR+LC)^2\|(B,A)-(B',A')\|_F^2
\left(
\|h_{B,A}(z)\|_F^2+\|h_{B',A'}(z)\|_F^2
\right).
\]
Averaging over the sample, we obtain
\begin{align*}
d_S^2(q,q')
&\le
\frac{2(b+LR+LC)^2}{N}
\|(B,A)-(B',A')\|_F^2
\sum_{i=1}^N
\left(
\|h_{B,A}(z_i)\|_F^2+\|h_{B',A'}(z_i)\|_F^2
\right)\\
&=
2(b+LR+LC)^2\|(B,A)-(B',A')\|_F^2
\bigl(V_S(B,A)+V_S(B',A')\bigr)\\
&\le
4u(b+LR+LC)^2\|(B,A)-(B',A')\|_F^2.
\end{align*}
Taking square roots yields
\begin{equation}\label{eq:metric-contrtaction}
d_S(q,q')
\le
2\sqrt u(b+LR+LC)\|(B,A)-(B',A')\|_F.
\end{equation}
Moreover, Eq.~\eqref{eq:h_bound} implies that, for every
$q\in\mathcal Q_u$,
\begin{align*}
d_S^2(q,0)
&=
\frac1N\sum_{i=1}^N\|h_{B,A}(z_i)\|_F^4\le
C(b+LR)^2
\frac1N\sum_{i=1}^N\|h_{B,A}(z_i)\|_F^2\\
&=
C(b+LR)^2V_S(B,A)
\le C(b+LR)^2u.
\end{align*}
Consequently,
\[
\sup_{q\in\mathcal Q_u}d_S(q,0)
\le\sqrt{Cu}(b+LR).
\]
Fix $0<\epsilon\le\sqrt{Cu}(b+LR)$. Then
\[
\frac{\epsilon}{2\sqrt u(b+LR+LC)}
\le
\frac{\sqrt C(b+LR)}{2(b+LR+LC)}
\le\frac{\sqrt C}{2}
\le2\sqrt{rC}.
\]
The localized parameter set
$\{(B,A)\in\mathcal H_{C,R}:V_S(B,A)\le u\}$
is contained in the Euclidean ball
$B_{\sqrt{rC}}\subset\mathbb R^{r(m+n)}$.
Applying Lemma~\ref{lem:cover-Euclidean} at scale
$\epsilon/[4\sqrt u(b+LR+LC)]$, this ball admits an  $\epsilon/[4\sqrt u(b+LR+LC)]$-cover
with $M$ centers satisfying
\[
\begin{aligned}
\log M
&\le
r(m+n)\log\left(
\frac{3\sqrt{rC}}
{\epsilon/[4\sqrt u(b+LR+LC)]}
\right)=
r(m+n)\log\left(
\frac{12\sqrt{urC}(b+LR+LC)}{\epsilon}
\right).
\end{aligned}
\]
As in the proof of Lemma~\ref{lem:H_CR}, select a point
from each covering ball that intersects the localized set.
The selected points lie in that set and form an
$\epsilon/[2\sqrt u(b+LR+LC)]$-cover of $\left\{(B,A)\in\mathcal H_{C,R},\;
V_S(B,A)\le u
\right\}$ with at most $M$
centers. Since both the centers and the covered points
satisfy $V_S(B,A)\le u$,
Eq.~\eqref{eq:metric-contrtaction} gives
\[
\log\mathcal N(\epsilon,\mathcal Q_u,d_S)
\le \log M
\le
r(m+n)\log\left(
\frac{12\sqrt{urC}(b+LR+LC)}{\epsilon}
\right).
\]
Applying Lemma~\ref{lem:Dudley}, followed by
Lemma~\ref{lem:int-log}, yields
\begin{align*}
\rad_S(\mathcal Q_u)
&\le12\int_0^{\sqrt{Cu}(b+LR)}\sqrt{\frac{\log\mathcal N(\epsilon,\mathcal Q_u,d_S)}{N}}\,d\epsilon\\
&\le12\sqrt{\frac{r(m+n)}{N}}\int_0^{\sqrt{Cu}(b+LR)}\sqrt{\log\left(\frac{12\sqrt{urC}(b+LR+LC)}{\epsilon}\right)}\,d\epsilon\\
&\le12\sqrt{Cu}(b+LR)\sqrt{\frac{r(m+n)}{N}}
\left[\sqrt{\log\left(12\sqrt r\left(1+\frac{LC}{b+LR}\right)\right)}+\frac{\sqrt\pi}{2}
\right]
=: \phi_N(u).
\end{align*}
Note that $\phi_N$ is a sub-root function, and its unique positive fixed
point satisfies
\begin{align*}
u_N^\star&=\frac{144C(b+LR)^2r(m+n)}{N}
\left[\sqrt{\log\left(12\sqrt r\left(1+\frac{LC}{b+LR}\right)\right)}+\frac{\sqrt\pi}{2}\right]^2\\
&\lesssim\frac{C(b+LR)^2r(m+n)}{N}\log\left(12\sqrt r\left(1+\frac{LC}{b+LR}\right)\right).
\end{align*}

Finally, apply Lemma~\ref{lem:local-rademacher} to the
deterministic class
$
\left\{
z\mapsto\|h_{B,A}(z)\|_F^2:
(B,A)\in\mathcal H_{C,R}
\right\}.
$ 
By Eq.~\eqref{eq:h_bound}, its functions take values in
$[0,C(b+LR)^2]$, and its empirical localizations are
precisely the classes $\mathcal Q_u$.
With
\[
\tilde b=C(b+LR)^2,
\qquad
u_0=\frac{C(b+LR)^2(x+6\log\log N)}{N},
\]
Lemma~\ref{lem:local-rademacher} gives, with probability at least $1-2e^{-x}$,
simultaneously for all $(B,A)\in\mathcal H_{C,R}$,
\begin{align*}
V(B,A)-2V_S(B,A)
&\le106u_N^\star+48u_0,\\
V_S(B,A)-2V(B,A)
&\le108u_N^\star+20u_0+38\sqrt{u_0u_N^\star}\le127u_N^\star+39u_0,
\end{align*}
where the last step uses
$2\sqrt{u_0u_N^\star}\le u_0+u_N^\star$.
Substituting the bounds on $u_N^\star$ and $u_0$ yields
\[
\begin{aligned}
&\max\left\{
V(B,A)-2V_S(B,A),\,
V_S(B,A)-2V(B,A)
\right\}\\
&\qquad\lesssim
\frac{C(b+LR)^2}{N}
\left[
r(m+n)\log\left(
12\sqrt r\left(1+\frac{LC}{b+LR}\right)
\right)
+x+\log\log N
\right],
\end{aligned}
\]
which proves both inequalities.
\end{proof}

\begin{proof}[Proof of Theorem~\ref{thm:uniform-convergence}]
We first consider $1\le N\le7$. By
Eqs.~\eqref{risk-in-h} and \eqref{eq:h_bound}, together
with the triangle inequality,
\begin{align*}
\|\nabla J(B,A)-\nabla J_S(B,A)\|_F
&=
\Big\|
\ebb_{z}h_{B,A}(z)
-\frac1N\sum_{i=1}^N h_{B,A}(z_i)
\Big\|_F\le
\ebb_{z}\|h_{B,A}(z)\|_F
+\frac1N\sum_{i=1}^N\|h_{B,A}(z_i)\|_F\\
&\le2\sqrt C(b+LR)
\lesssim
\frac{\sqrt C(b+LR)}{N}
\left(\Gamma_{C,R}+\log\frac4\delta\right).
\end{align*}

Now assume $N\ge8$. Applying Lemma~\ref{lem:auxi-V}
with $x=\log(4/\delta)$ yields an event $\mathcal E_1$,
with probability at least $1-\delta/2$, on which
\[
\begin{aligned}
V(B,A)-2V_S(B,A)
\lesssim
\frac{C(b+LR)^2}{N}
\left[
r(m+n)\log\left(
12\sqrt r\left(1+\frac{LC}{b+LR}\right)
\right)
+\log\frac4\delta+\log\log N
\right]
\end{aligned}
\]
holds simultaneously for all $(B,A)\in\mathcal H_{C,R}$.
Since $N\ge8$,
\[
r(m+n)\log\left(
12\sqrt r\left(1+\frac{LC}{b+LR}\right)
\right)
\le\Gamma_{C,R},
\qquad
\log\log N\le\log N\le\Gamma_{C,R}.
\]
Consequently, on $\mathcal E_1$, we have
\begin{equation}\label{eq:E_1_V}
V(B,A)-2V_S(B,A)
\lesssim
\frac{C(b+LR)^2}{N}
\left(\Gamma_{C,R}+\log\frac4\delta\right)
\end{equation}
simultaneously over $\mathcal H_{C,R}$.

Choose the covering radius
$
\epsilon
=
\frac{\sqrt C(b+LR)}{N(b+LR+LC)}.
$
Because
$
0<\epsilon\le\frac{\sqrt C}{N}\le2\sqrt{rC},
$
Lemma~\ref{lem:H_CR} provides an $\epsilon$-cover of
$\mathcal H_{C,R}$ with centers
\[
(B^{(j)},A^{(j)})\in\mathcal H_{C,R},
\qquad j\in[M],
\]
such that
\begin{equation}\label{eq:Gamma-cover-bound}
\log M
\le
r(m+n)\log\left(\frac{6\sqrt{rC}}{\epsilon}\right)=
r(m+n)\log\left(
6N\sqrt r\left(1+\frac{LC}{b+LR}\right)
\right)
=\Gamma_{C,R}.
\end{equation}
For each fixed $j\in[M]$,
applying Lemma~\ref{lem:Bernstein-Hilbert} with failure
probability $\delta/(2M)$, we obtain
\begin{equation}\label{eq:Bernstein_at_cover}
\begin{aligned}
&\|\nabla J(B^{(j)},A^{(j)})
-\nabla J_S(B^{(j)},A^{(j)})\|_F=
\big\|
\ebb_{z}h_{B^{(j)},A^{(j)}}(z)
-\frac1N\sum_{i=1}^N
h_{B^{(j)},A^{(j)}}(z_i)
\big\|_F\\
&\le
\frac{2\sqrt C(b+LR)}{N}\log\frac{4M}{\delta}
+
\sqrt{
\frac{2V(B^{(j)},A^{(j)})}{N}
\log\frac{4M}{\delta}
}\\
&\le
\frac{2\sqrt C(b+LR)}{N}
\left(\Gamma_{C,R}+\log\frac4\delta\right)
+
\sqrt{
\frac{2V(B^{(j)},A^{(j)})}{N}
\left(\Gamma_{C,R}+\log\frac4\delta\right)
},
\end{aligned}
\end{equation}
where the last inequality follows from
Eq.~\eqref{eq:Gamma-cover-bound}.

Taking a union bound over $j\in[M]$ yields an event
$\mathcal E_2$, with probability at least $1-\delta/2$. Hence,
$
\mathbb P(\mathcal E_1\cap\mathcal E_2)\ge1-\delta.
$
On this intersection, substituting Eq.~\eqref{eq:E_1_V}
into Eq.~\eqref{eq:Bernstein_at_cover} and using
$\sqrt{a+b}\le\sqrt a+\sqrt b$ gives
\begin{align}
&\|\nabla J(B^{(j)},A^{(j)})
-\nabla J_S(B^{(j)},A^{(j)})\|_F\notag\\
&\lesssim
\left[
\frac{V_S(B^{(j)},A^{(j)})}{N}
\left(\Gamma_{C,R}+\log\frac4\delta\right)
+
\frac{C(b+LR)^2}{N^2}
\left(\Gamma_{C,R}+\log\frac4\delta\right)^2
\right]^{\frac{1}{2}}+
\frac{\sqrt C(b+LR)}{N}
\left(\Gamma_{C,R}+\log\frac4\delta\right)\notag\\
&\lesssim
\sqrt{\frac{V_S(B^{(j)},A^{(j)})}{N}\left(\Gamma_{C,R}+\log\frac4\delta\right)}+\frac{\sqrt C(b+LR)}{N}\left(\Gamma_{C,R}+\log\frac4\delta\right).\label{eq:bound_at_cover}
\end{align}
We next extend the estimate to all of $\mathcal H_{C,R}$.
Fix any $(B,A)\in\mathcal H_{C,R}$ and choose $j\in[M]$
such that
\[
\|(B,A)-(B^{(j)},A^{(j)})\|_F\le\epsilon.
\]
By Eq.~\eqref{eq:h_bound}, for every $z$,
\begin{equation}\label{eq:local-h-contraction}
\|h_{B,A}(z)-h_{B^{(j)},A^{(j)}}(z)\|_F
\le
(b+LR+LC)\|(B,A)-(B^{(j)},A^{(j)})\|_F
\le
(b+LR+LC)\epsilon.
\end{equation}
The triangle inequality gives
\begin{multline}\label{eq:gen_gap_decomp}
\|\nabla J(B,A)-\nabla J_S(B,A)\|_F
\le
\underbrace{
\|\nabla J(B,A)-\nabla J(B^{(j)},A^{(j)})\|_F
}_{\mathrm I}+\\
\underbrace{
\|\nabla J(B^{(j)},A^{(j)})
-\nabla J_S(B^{(j)},A^{(j)})\|_F
}_{\mathrm{II}}+
\underbrace{
\|\nabla J_S(B^{(j)},A^{(j)})
-\nabla J_S(B,A)\|_F
}_{\mathrm{III}}.
\end{multline}
We bound these three terms separately.

By Jensen's inequality for the product Frobenius norm
and Eq.~\eqref{eq:local-h-contraction},
\begin{align*}
\mathrm I&=
\left\|
\ebb_{z}
\left[
h_{B,A}(z)-h_{B^{(j)},A^{(j)}}(z)
\right]
\right\|_F
\le
\ebb_{z}
\|h_{B,A}(z)-h_{B^{(j)},A^{(j)}}(z)\|_F\le
(b+LR+LC)\epsilon
=
\frac{\sqrt C(b+LR)}{N}.
\end{align*}
Similarly, the triangle inequality gives
\begin{align*}
\mathrm{III}
&=
\left\|
\frac1N\sum_{i=1}^N
\left[
h_{B^{(j)},A^{(j)}}(z_i)-h_{B,A}(z_i)
\right]
\right\|_F\le
\frac1N\sum_{i=1}^N
\|h_{B^{(j)},A^{(j)}}(z_i)-h_{B,A}(z_i)\|_F\le
\frac{\sqrt C(b+LR)}{N}.
\end{align*} 
For $\mathrm{II}$,
Using $\|U+V\|_F^2\le2\|U\|_F^2+2\|V\|_F^2$, we obtain
\begin{align*}
V(B^{(j)},A^{(j)})
&=
\ebb_{z}
\|h_{B^{(j)},A^{(j)}}(z)\|_F^2=
\ebb_{z}
\left\|
h_{B,A}(z)
+h_{B^{(j)},A^{(j)}}(z)
-h_{B,A}(z)
\right\|_F^2\\
&\le
2V(B,A)
+
2\ebb_{z}
\|h_{B^{(j)},A^{(j)}}(z)-h_{B,A}(z)\|_F^2\le
2V(B,A)+2(b+LR+LC)^2\epsilon^2\\
&=
2V(B,A)+\frac{2C(b+LR)^2}{N^2}.
\end{align*}
Substituting Eq.~\eqref{eq:E_1_V} into this bound yields
\begin{align*}
V(B^{(j)},A^{(j)})
&\lesssim
V_S(B,A)
+
\frac{C(b+LR)^2}{N}
\left(\Gamma_{C,R}+\log\frac4\delta\right)
+
\frac{C(b+LR)^2}{N^2}\\
&\lesssim
V_S(B,A)
+
\frac{C(b+LR)^2}{N}
\left(\Gamma_{C,R}+\log\frac4\delta\right).
\end{align*}
Substituting this estimate into  Eq.~\eqref{eq:Bernstein_at_cover}
and using $\sqrt{a+b}\le\sqrt a+\sqrt b$, we obtain
\begin{align*}
\mathrm{II}
&\lesssim
\left(
\frac{V_S(B,A)}{N}
\left(\Gamma_{C,R}+\log\frac4\delta\right)
+
\frac{C(b+LR)^2}{N^2}
\left(\Gamma_{C,R}+\log\frac4\delta\right)^2
\right)^{\frac{1}{2}}+
\frac{\sqrt C(b+LR)}{N}
\left(\Gamma_{C,R}+\log\frac4\delta\right)\\
&\lesssim
\sqrt{
\frac{V_S(B,A)}{N}
\left(\Gamma_{C,R}+\log\frac4\delta\right)
}
+
\frac{\sqrt C(b+LR)}{N}
\left(\Gamma_{C,R}+\log\frac4\delta\right).
\end{align*}
Substituting these three estimates into
Eq.~\eqref{eq:gen_gap_decomp} gives
\[
\begin{aligned}
\|\nabla J(B,A)-\nabla J_S(B,A)\|_F
\lesssim{}&
\sqrt{
\frac{V_S(B,A)}{N}
\left(\Gamma_{C,R}+\log\frac4\delta\right)
}+
\frac{\sqrt C(b+LR)}{N}
\left(\Gamma_{C,R}+\log\frac4\delta\right).
\end{aligned}
\]
This bound holds simultaneously for all
$(B,A)\in\mathcal H_{C,R}$ on $\mathcal E_1\cap\mathcal E_2$, which completes the proof.
\end{proof}

\section{Proof of Generalization Analysis of LoRA}

Our convergence analysis requires some concentration inequalities on martingales. Part (a) of Lemma~\ref{lem:martingale} gives the standard Azuma–Hoeffding inequality, while part (b) gives the Freedman's inequality to incorporate the information of conditional variance~\citep{zhang2005data}. Lemma~\ref{lem:pinelis} is a Pinelis-Bernstein inequality for martingale difference sequences in
a Hilbert space~\citep{tarres2014online}.

\begin{lemma}\label{lem:martingale}
  Let $z_1,\ldots,z_n$ be a sequence of random variables such that $z_k$ may depend on the previous random variables $z_1,\ldots,z_{k-1}$ for all $k=1,\ldots,n$. Consider a sequence of functionals $\xi_k(z_1,\ldots,z_k),k=1,\ldots,n$.
  Let $\sigma_n^2=\sum_{k=1}^{n}\ebb_{z_k}\big[\big(\xi_k-\ebb_{z_k}[\xi_k]\big)^2\big]$ be the conditional variance.
  \begin{enumerate}
    \item[(a)] Assume that $|\xi_k-\ebb_{z_k}[\xi_k]|\leq b_k$ for each $k$. Let $\delta\in(0,1)$. With probability at least $1-\delta$ we have
    \begin{equation}\label{hoeffding}
      \sum_{k=1}^{n}\xi_k-\sum_{k=1}^{n}\ebb_{z_k}[\xi_k]\leq \Big(2\sum_{k=1}^{n}b_k^2\log\frac{1}{\delta}\Big)^{\frac{1}{2}}.
    \end{equation}
    \item[(b)] Assume that $\xi_k-\ebb_{z_k}[\xi_k]\leq b$ for each $k$. Let $\rho\in(0,1]$ and $\delta\in(0,1)$. With probability at least $1-\delta$ we have
    \begin{equation}\label{bernstein}
      \sum_{k=1}^{n}\xi_k-\sum_{k=1}^{n}\ebb_{z_k}[\xi_k]\leq \frac{\rho\sigma_n^2}{b}+\frac{b\log\frac{1}{\delta}}{\rho}.
    \end{equation}
  \end{enumerate}
\end{lemma}

\begin{lemma}\label{lem:pinelis}
Let $\{\xi_k\}_{k\in\nbb}$ be a matrix martingale difference sequence in $\rbb^{m \times n}$. Suppose that almost surely $\|\xi_k\|_F\leq B$ and $\sum_{k=1}^{t}\ebb[\|\xi_k\|_F^2|\xi_1,\ldots,\xi_{k-1}]\leq\sigma_t^2$. Then, for any $0<\delta<1$, the following inequality holds with probability at least $1-\delta$
  \[
    \max_{1\leq j\leq t}\big\|\sum_{k=1}^{j}\xi_k\big\|_F\leq 2\Big(\frac{B}{3}+\sigma_t\Big)\log(2/\delta).
  \]
\end{lemma}

\subsection{Proof of Convergence of LoRA}

The following lemma shows how the objective function changes within a single iteration.
\begin{lemma}[One-step Descent]
\label{lem:SGD-one-step-descent}
Under Assumptions~\ref{ass:smoothness} and \ref{ass:variance}, we have
\begin{equation}\label{eq:SGD-one-step}
F_S(B_{t+1}A_{t+1})
\le
F_S(B_tA_t)
-\eta_t\left(
\langle B_t^\top G_t,B_t^\top g_t\rangle
+\langle G_tA_t^\top,g_tA_t^\top\rangle
\right)+\frac{H_t\eta_t^2\left(
\|B_t^\top g_t\|_F^2+\|g_tA_t^\top\|_F^2
\right)}{2}
.
\end{equation}
\end{lemma}

\begin{proof}
By $L$-smoothness and the definition of $b$, for every
$i\in[N]$,
\begin{align*}
\|\nabla f(B_tA_t;z_i)\|_F
&\le
\|\nabla f(0;z_i)\|_F
+\|\nabla f(B_tA_t;z_i)-\nabla f(0;z_i)\|_F\\
&\le b+L\|B_tA_t\|_F
=M_t.
\end{align*}
In particular, $\|g_t\|_F\le M_t$. Averaging over $i\in [N]$, and applying
the triangle inequality gives
\[
\|G_t\|_F
\le
\frac1N\sum_{i=1}^N
\|\nabla f(B_tA_t;z_i)\|_F
\le M_t.
\]
Consequently, we have
\begin{equation}\label{GG-bound}
\|g_t\|_2\le\|g_t\|_F\le M_t,
\qquad
\|G_t\|_2\le\|G_t\|_F\le M_t.
\end{equation}
Expanding the simultaneous updates in Eq.~\eqref{LoRA-SGD}
gives
\begin{align*}
B_{t+1}A_{t+1}
&=
(B_t-\eta_tg_tA_t^\top)
(A_t-\eta_tB_t^\top g_t)\\
&=
B_tA_t
-\eta_tB_tB_t^\top g_t
-\eta_tg_tA_t^\top A_t
+\eta_t^2(g_tA_t^\top)(B_t^\top g_t).
\end{align*}
Subtracting $B_tA_t$ from both sides, we obtain
\begin{equation}\label{eq:contractive}
B_{t+1}A_{t+1}-B_tA_t
=
-\eta_t\bigl(B_tB_t^\top g_t+g_tA_t^\top A_t\bigr)
+\eta_t^2(g_tA_t^\top)(B_t^\top g_t).
\end{equation}
Using the triangle inequality and the matrix inequalities
$\|XY\|_F\le\|X\|_2\|Y\|_F$, we have
\begin{equation}\label{eq:bound_1}
\begin{aligned}
\|B_tB_t^\top g_t+g_tA_t^\top A_t\|_F
&\le
\|B_tB_t^\top g_t\|_F
+\|g_tA_t^\top A_t\|_F\le
\|B_t\|_2\|B_t^\top g_t\|_F
+\|A_t\|_2\|g_tA_t^\top\|_F\\
&\le
\sqrt{\|A_t\|_2^2+\|B_t\|_2^2}\,
\sqrt{\|B_t^\top g_t\|_F^2+\|g_tA_t^\top\|_F^2},
\end{aligned}
\end{equation}
where the last inequality follows from the Cauchy-Schwarz inequality.
For the quadratic stepsize term, we have
\begin{align*}
\|(g_tA_t^\top)(B_t^\top g_t)\|_F
&\le
\|g_tA_t^\top\|_2\|B_t^\top g_t\|_F\le
\|g_t\|_2\|A_t\|_2\|B_t^\top g_t\|_F,
\end{align*}
and
\begin{align*}
\|(g_tA_t^\top)(B_t^\top g_t)\|_F
&\le
\|g_tA_t^\top\|_F\|B_t^\top g_t\|_2\le
\|g_t\|_2\|B_t\|_2\|g_tA_t^\top\|_F.
\end{align*}
Averaging these two upper bounds yields
\begin{equation}\label{eq:bound_2}
\begin{aligned}
\|(g_tA_t^\top)(B_t^\top g_t)\|_F
&\le
\frac{\|g_t\|_2}{2}
\left(
\|A_t\|_2\|B_t^\top g_t\|_F
+\|B_t\|_2\|g_tA_t^\top\|_F
\right)\\
&\le
\frac{M_t}{2}
\sqrt{\|A_t\|_2^2+\|B_t\|_2^2}\,
\sqrt{\|B_t^\top g_t\|_F^2+\|g_tA_t^\top\|_F^2},
\end{aligned}
\end{equation}
where the second inequality follows from
Cauchy--Schwarz inequality and Eq.~\eqref{GG-bound}.  
Combining Eqs.~\eqref{eq:contractive}--\eqref{eq:bound_2},
we obtain
\begin{align*}
\|B_{t+1}A_{t+1}-B_tA_t\|_F
&\le
\eta_t\|B_tB_t^\top g_t+g_tA_t^\top A_t\|_F
+\eta_t^2\|(g_tA_t^\top)(B_t^\top g_t)\|_F\\
&\le
\eta_t
\sqrt{\|A_t\|_2^2+\|B_t\|_2^2}\,
\sqrt{\|B_t^\top g_t\|_F^2+\|g_tA_t^\top\|_F^2}\\
&\quad+
\frac{\eta_t^2M_t}{2}
\sqrt{\|A_t\|_2^2+\|B_t\|_2^2}\,
\sqrt{\|B_t^\top g_t\|_F^2+\|g_tA_t^\top\|_F^2}\\
&=
\eta_t\left(1+\frac{\eta_tM_t}{2}\right)
\sqrt{\|A_t\|_2^2+\|B_t\|_2^2}\,
\sqrt{\|B_t^\top g_t\|_F^2+\|g_tA_t^\top\|_F^2}.
\end{align*}
Squaring both sides gives
\begin{equation}\label{eq:contractive_F^2}
\begin{aligned}
\|B_{t+1}A_{t+1}-B_tA_t\|_F^2
\le{}&
\eta_t^2
\left(1+\frac{\eta_tM_t}{2}\right)^2
\bigl(\|A_t\|_2^2+\|B_t\|_2^2\bigr)
\left(
\|B_t^\top g_t\|_F^2+\|g_tA_t^\top\|_F^2
\right).
\end{aligned}
\end{equation}
Since $F_S$ is $L$-smooth, we know
\begin{equation}\label{eq:one-step-1}
\begin{aligned}
F_S(B_{t+1}A_{t+1})
\le
F_S(B_tA_t)
+\langle G_t,B_{t+1}A_{t+1}-B_tA_t\rangle+\frac L2\|B_{t+1}A_{t+1}-B_tA_t\|_F^2.
\end{aligned}
\end{equation}
We next bound the inner-product term.
By the definition of the Frobenius inner product,
\[
\langle G_t,B_tB_t^\top g_t\rangle=
\operatorname{tr}(G_t^\top B_tB_t^\top g_t)=
\operatorname{tr}\bigl((B_t^\top G_t)^\top
(B_t^\top g_t)\bigr)=
\langle B_t^\top G_t,B_t^\top g_t\rangle_.
\]
Similarly,
\[
\langle G_t,g_tA_t^\top A_t\rangle=
\operatorname{tr}(G_t^\top g_tA_t^\top A_t)=
\operatorname{tr}(A_tG_t^\top g_tA_t^\top)=
\langle G_tA_t^\top,g_tA_t^\top\rangle.
\]
For the quadratic term,
\begin{align*}
\bigl|
\langle G_t,(g_tA_t^\top)(B_t^\top g_t)\rangle
\bigr|
&=
\bigl|
\langle G_t(B_t^\top g_t)^\top,g_tA_t^\top\rangle_F
\bigr|\le
\|G_t(B_t^\top g_t)^\top\|_F
\|g_tA_t^\top\|_F\\
&\le
\|G_t\|_2
\|B_t^\top g_t\|_F
\|g_tA_t^\top\|_F\le
\frac{\|G_t\|_2}{2}
\left(
\|B_t^\top g_t\|_F^2+\|g_tA_t^\top\|_F^2
\right),
\end{align*}
where the last inequality uses $2ab\le a^2+b^2$.
Combining these estimates with
Eqs.~\eqref{eq:contractive} and \eqref{eq:contractive_F^2},
we obtain
\begin{align*}
&\langle G_t,B_{t+1}A_{t+1}-B_tA_t\rangle_F
+\frac L2\|B_{t+1}A_{t+1}-B_tA_t\|_F^2\\
&=
\left\langle
G_t,
-\eta_t\bigl(B_tB_t^\top g_t+g_tA_t^\top A_t\bigr)
+\eta_t^2(g_tA_t^\top)(B_t^\top g_t)
\right\rangle+
\frac L2\|B_{t+1}A_{t+1}-B_tA_t\|_F^2\\
&=
-\eta_t\left(
\langle B_t^\top G_t,B_t^\top g_t\rangle
+\langle G_tA_t^\top,g_tA_t^\top\rangle
\right)+
\eta_t^2
\langle G_t,(g_tA_t^\top)(B_t^\top g_t)\rangle
+\frac L2\|B_{t+1}A_{t+1}-B_tA_t\|_F^2\\
&\le
-\eta_t\left(
\langle B_t^\top G_t,B_t^\top g_t\rangle
+\langle G_tA_t^\top,g_tA_t^\top\rangle
\right)+
\frac{\eta_t^2\|G_t\|_2}{2}
\left(
\|B_t^\top g_t\|_F^2+\|g_tA_t^\top\|_F^2
\right)
+\frac L2\|B_{t+1}A_{t+1}-B_tA_t\|_F^2\\
&\!\le\!
\!-\eta_t\!\left(
\langle B_t^\top G_t,B_t^\top g_t\rangle
\!+\!\langle G_tA_t^\top,g_tA_t^\top\rangle
\right)\!+\!
\frac{\eta_t^2}{2}\!
\left(\!
\|G_t\|_2
\!+\!L\bigl(\|A_t\|_2^2\!+\!\|B_t\|_2^2\bigr)
\Big(\!1\!+\!\frac{\eta_tM_t}{2}\!\Big)^2
\!\right)
\left(
\|B_t^\top g_t\|_F^2\!+\!\|g_tA_t^\top\|_F^2
\right)\\
&\le
-\eta_t\left(
\langle B_t^\top G_t,B_t^\top g_t\rangle
+\langle G_tA_t^\top,g_tA_t^\top\rangle
\right)+
\frac{\eta_t^2H_t}{2}
\left(
\|B_t^\top g_t\|_F^2+\|g_tA_t^\top\|_F^2
\right).
\end{align*}
For the last inequality, we used
$\|G_t\|_2\le M_t$ to obtain
\begin{align*}
&\|G_t\|_2
+L\bigl(\|A_t\|_2^2+\|B_t\|_2^2\bigr)
\left(1+\frac{\eta_tM_t}{2}\right)^2\le
M_t
+L\left(1+\frac{\eta_t M_t}{2}\right)^2
\bigl(\|A_t\|_2^2+\|B_t\|_2^2\bigr)
=H_t.
\end{align*}
Substituting the preceding bound into
Eq.~\eqref{eq:one-step-1} yields the stated bound in Eq.~\eqref{eq:SGD-one-step}.
\end{proof}

The following lemma decomposes the one-step descent bound in Eq.~\eqref{eq:SGD-one-step} into a gradient descent term, the martingale difference, and a conditional variance term accounting for the stochastic gradient noise.

\begin{lemma}\label{lem:SGD-martingale-decomp}
Under Assumptions~\ref{ass:smoothness} and~\ref{ass:variance},
let $\xi_t=g_t-G_t$. The one-step descent bound admits the
following martingale decomposition:
\begin{align}
F_S(B_{t+1}A_{t+1})
&\le F_S(B_tA_t)
-\eta_t\left(1-\frac{\eta_tH_t}{2}\right)
\Bigl(
\|B_t^\top G_t\|_F^2+\|G_tA_t^\top\|_F^2
\Bigr)
\nonumber\\
&\quad
+Z_t+Y_t
+\frac{\eta_t^2H_t}{2}
\ebb_{i_t}\Bigl(
\|B_t^\top\xi_t\|_F^2+\|\xi_tA_t^\top\|_F^2
\Bigr),
\label{eq:decomp_Z_Y}
\end{align}
where
\[
\begin{aligned}
Z_t
&=-\eta_t(1-\eta_tH_t)
\Bigl(
\langle B_t^\top G_t,B_t^\top\xi_t\rangle
+\langle G_tA_t^\top,\xi_tA_t^\top\rangle
\Bigr),\\
Y_t
&=\frac{\eta_t^2H_t}{2}
\Bigl[
\|B_t^\top\xi_t\|_F^2+\|\xi_tA_t^\top\|_F^2
-\ebb_{i_t}\Bigl(
\|B_t^\top\xi_t\|_F^2+\|\xi_tA_t^\top\|_F^2
\Bigr)
\Bigr].
\end{aligned}
\]
\end{lemma}

\begin{proof}
Substitute $g_t=G_t+\xi_t$. Linearity of the inner product gives
\begin{align}
&\langle B_t^\top G_t,B_t^\top g_t\rangle
+\langle G_tA_t^\top,g_tA_t^\top\rangle
=
\|B_t^\top G_t\|_F^2+\|G_tA_t^\top\|_F^2
+\langle B_t^\top G_t,B_t^\top\xi_t\rangle
+\langle G_tA_t^\top,\xi_tA_t^\top\rangle.
\label{eq:martingale_decomp1}
\end{align}
Similarly, expanding the squared Frobenius norms yields
\begin{multline}
\|B_t^\top g_t\|_F^2+\|g_tA_t^\top\|_F^2
=
\|B_t^\top G_t\|_F^2+\|G_tA_t^\top\|_F^2
+\|B_t^\top\xi_t\|_F^2+\|\xi_tA_t^\top\|_F^2\\
+2\Bigl(
\langle B_t^\top G_t,B_t^\top\xi_t\rangle
+\langle G_tA_t^\top,\xi_tA_t^\top\rangle
\Bigr).
\label{eq:martingale_decomp2}
\end{multline}
Substituting Eqs.~\eqref{eq:martingale_decomp1}
and~\eqref{eq:martingale_decomp2} into the one-step descent
bound, the cross terms have coefficients
$-\eta_t+\eta_t^2H_t=-\eta_t(1-\eta_tH_t)$ and therefore
combine into $Z_t$. This gives
\begin{equation}\label{eq:decomp_Z}
\begin{aligned}
F_S(B_{t+1}A_{t+1})&\le F_S(B_tA_t)
-\eta_t\Bigl(
\|B_t^\top G_t\|_F^2+\|G_tA_t^\top\|_F^2
\Bigr)+Z_t\\
&\quad
+\frac{\eta_t^2H_t}{2}
\Bigl(
\|B_t^\top G_t\|_F^2+\|G_tA_t^\top\|_F^2
+\|B_t^\top\xi_t\|_F^2+\|\xi_tA_t^\top\|_F^2
\Bigr)
\end{aligned}
\end{equation}
By the definition of $Y_t$,
\[
\begin{aligned}
&\frac{\eta_t^2H_t}{2}
\Bigl(
\|B_t^\top\xi_t\|_F^2+\|\xi_tA_t^\top\|_F^2
\Bigr)=
Y_t+\frac{\eta_t^2H_t}{2}
\ebb_{i_t}\Bigl(
\|B_t^\top\xi_t\|_F^2+\|\xi_tA_t^\top\|_F^2
\Bigr).
\end{aligned}
\]
Substituting this identity into Eq.~\eqref{eq:decomp_Z}
and combining the terms involving
$\|B_t^\top G_t\|_F^2+\|G_tA_t^\top\|_F^2$
give Eq.~\eqref{eq:decomp_Z_Y}.
\end{proof}

\subsubsection{Proof of Theorem~\ref{thm:SGD-general}}
Following the proof sketch, we proceed in two steps. First, we establish a high-probability event on which the required martingale concentration bounds hold simultaneously. We then work on this event and prove the claimed bounds by induction.

\begin{proof}[Proof of Lemma~\ref{lem:SGD-weighted-gradient-fatcor-growth}]
Since $T\ge1$ and $J_S$ is nonnegative, we will directly use the following inequalities in the analysis: (recall $C_0 = 1+ f_0+\|A_1\|_2^2 +\|B_1\|_2^2$ and $C=2(\|A_1\|_2^2+\|B_1\|_2^2)+T^{\frac{1}{4}}$)
\[
\|A_1\|_2^2+\|B_1\|_2^2\le\frac C2,
\qquad
T^{\frac{1}{4}}\le C,
\qquad
C\le2C_0T^{\frac{1}{4}}\le16C_0T^{\frac{1}{4}}.
\]
Eq.~\eqref{GG-bound} shows 
\[
\|g_t\|_2\le\|g_t\|_F\le M_t,
\qquad
\|G_t\|_2\le\|G_t\|_F\le M_t.
\]
Writing $\xi_t=g_t-G_t$, unbiasedness and
Assumption~\ref{ass:variance} imply
\begin{equation}\label{xi}
\ebb_{i_t}[\xi_t]=0,
\qquad
\ebb_{i_t}\|\xi_t\|_F^2\le\sigma^2,
\qquad
\|\xi_t\|_F\le2M_t.
\end{equation}

\textbf{Step 1: Martingale decomposition and concentration.} With $C$ as defined in the statement,
define
\[
I_t
:=
\ibb_{\{\|A_t\|_2^2+\|B_t\|_2^2\le C\}}.
\]
For the weighted gradient bound, introduce the localized version of scalar
martingale difference sequences given in Lemma~\ref{lem:SGD-martingale-decomp}.
\begin{equation}\label{eq:scalar-martingale-definitions}
\begin{aligned}
Z_t
&=
-I_t\eta_t(1-\eta_tH_t)
\left(
\langle B_t^\top G_t,B_t^\top\xi_t\rangle
+
\langle G_tA_t^\top,\xi_tA_t^\top\rangle
\right),\\
Y_t
&=
\frac{I_t\eta_t^2H_t}{2}
\Bigl[
\|B_t^\top\xi_t\|_F^2+\|\xi_tA_t^\top\|_F^2
-\ebb_{i_t}
\bigl(
\|B_t^\top\xi_t\|_F^2+\|\xi_tA_t^\top\|_F^2
\bigr)
\Bigr].
\end{aligned}
\end{equation}
For the factor growth bound, define the matrix
martingale difference sequence
\begin{equation}\label{eq:weighted-factor-martingale}
\zeta_t
:=
-I_t\eta_t
\begin{pmatrix}
B_t^\top\xi_t&0\\
0&\xi_tA_t^\top
\end{pmatrix}.
\end{equation}
Eq.~\eqref{xi} gives
\[
\ebb_{i_t}[Z_t]=0,
\qquad
\ebb_{i_t}[Y_t]=0,
\qquad
\ebb_{i_t}[\zeta_t]=0.
\]
Moreover,
\begin{equation}\label{eq:weighted-noise-energy}
\ebb_{i_t}
\left[
\|B_t^\top\xi_t\|_F^2+\|\xi_tA_t^\top\|_F^2
\right]
\le
\bigl(\|A_t\|_2^2+\|B_t\|_2^2\bigr)
\ebb_{i_t}\|\xi_t\|_F^2\le
\sigma^2\bigl(\|A_t\|_2^2+\|B_t\|_2^2\bigr).
\end{equation}
\textbf{We first derive concentration bounds on $\{I_t=1\}$.}
Let $\eta^\star=\max_{t\le T}\eta_t$.
Eq.~\eqref{eq:eta_t} implies
\begin{equation}\label{eq:eta_star}
\eta^\star
\le
\frac{1}{
64\bigl[(b+8L\sqrt rC_0)^2+2\sigma^2\bigr]
T^{\frac{3}{4}}\log(4T/\delta)
}.
\end{equation}
Since $\operatorname{rank}(BA)\le r$, we know
\[
\|BA\|_F
\le\sqrt r\,\|BA\|_2
\le\sqrt r\,\|B\|_2\|A\|_2
\le\frac{\sqrt r}{2}
\bigl(\|A\|_2^2+\|B\|_2^2\bigr).
\]
Thus, we have
\begin{equation}\label{eq:M_t}
\begin{aligned}
M_t
&=b+L\|B_tA_t\|_F\le
b+\frac{L\sqrt r}{2}
\bigl(\|A_t\|_2^2+\|B_t\|_2^2\bigr)\\
&\le b+\frac{L\sqrt r}{2}C\le b+8L\sqrt rC_0T^{\frac{1}{4}}
\le(b+8L\sqrt rC_0)T^{\frac{1}{4}}.
\end{aligned}
\end{equation}
It then follows that
\begin{equation}\label{eq:weighted-eta}
\begin{aligned}
\eta_tM_t
&\le
\eta^\star(b+8L\sqrt rC_0)T^{\frac{1}{4}}\le
\frac{b+8L\sqrt rC_0}{
64\bigl[(b+8L\sqrt rC_0)^2+2\sigma^2\bigr]
T^{\frac{1}{2}}\log(4T/\delta)
}\\
&\le
\frac{1}{
64(b+8L\sqrt rC_0)T^{\frac{1}{2}}\log(4T/\delta)
}\le\frac1{512}<\frac12.
\end{aligned}
\end{equation}
Here we used $b+8L\sqrt rC_0\ge8$.
It follows that
\begin{equation}\label{eq:weighted-local-H}
\begin{aligned}
H_t
&=
M_t+
L\left(1+\frac{\eta_tM_t}{2}\right)^2
\bigl(\|A_t\|_2^2+\|B_t\|_2^2\bigr)\\
&\le
(b+8L\sqrt rC_0)T^{\frac{1}{4}}
+\frac{25}{16}LC\le
(b+8L\sqrt rC_0)T^{\frac{1}{4}}+2LC\\
&\le
\bigl(b+8L\sqrt rC_0+32LC_0\bigr)T^{\frac{1}{4}}\le5(b+8L\sqrt rC_0)T^{\frac{1}{4}}.
\end{aligned}
\end{equation}
Combining Eqs.~\eqref{eq:eta_star} and
\eqref{eq:weighted-local-H} gives
\begin{equation}\label{eq:weighted-local-curvature}
\begin{aligned}
\eta_tH_t
&\le
5\eta^\star(b+8L\sqrt rC_0)T^{\frac{1}{4}}\le
\frac{5}{
64(b+8L\sqrt rC_0)T^{\frac{1}{2}}\log(4T/\delta)
}
\le\frac5{512}<\frac12.
\end{aligned}
\end{equation}
On $\{I_t=1\}$, Eq.~\eqref{eq:decomp_Z_Y} in
Lemma~\ref{lem:SGD-martingale-decomp} therefore gives
\begin{equation}\label{eq:one-step-mixed_1}
\begin{aligned}
F_S(B_{t+1}A_{t+1})
&\le
F_S(B_tA_t)
-\eta_t\left(1-\frac{\eta_tH_t}{2}\right)
\left(
\|B_t^\top G_t\|_F^2+\|G_tA_t^\top\|_F^2
\right)\\
&\quad+
Z_t+Y_t
+\frac{\eta_t^2H_t}{2}
\ebb_{i_t}
\left(
\|B_t^\top\xi_t\|_F^2+\|\xi_tA_t^\top\|_F^2
\right).
\end{aligned}
\end{equation}
Set
\begin{equation}\label{eq:weighted-martingale-constants}
c_{Z,T}:=\frac{C_0}{2\log(4T/\delta)},
\qquad
c_{Y,T}:=\frac{C_0}{4\log(4T/\delta)}.
\end{equation}
To control $Z_t$, observe that,
\begin{equation}\label{eq:grad_F^2}
\|B_t^\top G_t\|_F^2+\|G_tA_t^\top\|_F^2
\le
\bigl(\|B_t\|_2^2+\|A_t\|_2^2\bigr)\|G_t\|_F^2\le CM_t^2.
\end{equation}
Similarly,
\begin{equation}\label{eq:xi_mixed_F^2}
\|B_t^\top\xi_t\|_F^2+\|\xi_tA_t^\top\|_F^2
\le
\bigl(\|B_t\|_2^2+\|A_t\|_2^2\bigr)\|\xi_t\|_F^2
\le4CM_t^2.
\end{equation}
Since $|1-\eta_tH_t|\le1$,
the Cauchy--Schwarz inequality yields
\begin{align}
|Z_t|
&\le
I_t\eta_t|1-\eta_tH_t|
\left(
\|B_t^\top G_t\|_F\|B_t^\top\xi_t\|_F
+
\|G_tA_t^\top\|_F\|\xi_tA_t^\top\|_F
\right)
\nonumber\\
&\le
I_t\eta_t
\left(
\|B_t^\top G_t\|_F^2+\|G_tA_t^\top\|_F^2
\right)^{\frac{1}{2}}
\left(
\|B_t^\top\xi_t\|_F^2+\|\xi_tA_t^\top\|_F^2
\right)^{\frac{1}{2}}
\label{eq:Z_k1}\\
&\le
2I_t\eta_tCM_t^2
\le
2\eta^\star C(b+8L\sqrt rC_0)^2T^{\frac{1}{2}}
\label{eq:Z_k2}\\
&\le
\frac{
32C_0(b+8L\sqrt rC_0)^2T^{\frac{3}{4}}
}{
64\bigl[(b+8L\sqrt rC_0)^2+2\sigma^2\bigr]
T^{\frac{3}{4}}\log(4T/\delta)
}
\le c_{Z,T}.\label{eq:Z_k3}
\end{align}
Here Eq.~\eqref{eq:Z_k1} uses
$(ac+bd)^2\le(a^2+b^2)(c^2+d^2)$,
Eq.~\eqref{eq:Z_k2} uses Eq.~\eqref{eq:M_t},
and Eq.~\eqref{eq:Z_k3} uses
$C\le16C_0T^{\frac{1}{4}}$ and Eq.~\eqref{eq:eta_star}.

Using Eq.~\eqref{eq:weighted-noise-energy}, we also obtain
\[
\begin{aligned}
\ebb_{i_t}[Z_t^2]
&\le
I_t\eta_t^2
\left(
\|B_t^\top G_t\|_F^2+\|G_tA_t^\top\|_F^2
\right)
\ebb_{i_t}
\left(
\|B_t^\top\xi_t\|_F^2+\|\xi_tA_t^\top\|_F^2
\right)\\
&\le
I_t\sigma^2\eta_t^2C
\left(
\|B_t^\top G_t\|_F^2+\|G_tA_t^\top\|_F^2
\right)\le
\frac{c_{Z,T}}4 I_t\eta_t
\left(
\|B_t^\top G_t\|_F^2+\|G_tA_t^\top\|_F^2
\right),
\end{aligned}
\]
where the last inequality follows from
\[
\begin{aligned}
4\sigma^2\eta_tC
&\le4\sigma^2\eta^\star C\le
\frac{
64\sigma^2C_0T^{\frac{1}{4}}
}{
64\bigl[(b+8L\sqrt rC_0)^2+2\sigma^2\bigr]
T^{\frac{3}{4}}\log(4T/\delta)
}\le
\frac{C_0}{2T^{\frac{1}{2}}\log(4T/\delta)}
\le c_{Z,T}.
\end{aligned}
\]

Next, consider the nonnegative term centered in $Y_t$.
Eqs.~\eqref{eq:weighted-local-H},
\eqref{eq:xi_mixed_F^2}, and \eqref{eq:M_t} imply
\begin{align}
0
&\le
\frac{I_t\eta_t^2H_t}{2}
\left(
\|B_t^\top\xi_t\|_F^2+\|\xi_tA_t^\top\|_F^2
\right)
\le
\frac{
5I_t(\eta^\star)^2(b+8L\sqrt rC_0)T^{\frac{1}{4}}
}{2}
\left(
\|B_t^\top\xi_t\|_F^2+\|\xi_tA_t^\top\|_F^2
\right)
\label{eq:noise_1}\\
&\le
10I_t(\eta^\star)^2CM_t^2
(b+8L\sqrt rC_0)T^{\frac{1}{4}}
\le
10(\eta^\star)^2C
(b+8L\sqrt rC_0)^3T^{\frac{3}{4}}
\label{eq:noise_3}\\
&=
\left[
5\eta^\star(b+8L\sqrt rC_0)T^{\frac{1}{4}}
\right]
\left[
2\eta^\star C(b+8L\sqrt rC_0)^2T^{\frac{1}{2}}
\right]
\le\frac12c_{Z,T}=c_{Y,T}.
\nonumber
\end{align}
Indeed, Eqs.~\eqref{eq:Z_k2}--\eqref{eq:Z_k3}
bound the second bracket by $c_{Z,T}$, while
Eq.~\eqref{eq:eta_star} gives
\[
\begin{aligned}
5\eta^\star(b+8L\sqrt rC_0)T^{\frac{1}{4}}
&\le
\frac{
5(b+8L\sqrt rC_0)
}{
64\bigl[(b+8L\sqrt rC_0)^2+2\sigma^2\bigr]
T^{\frac{1}{2}}\log(4T/\delta)
}\\
&\le
\frac{5}{
64(b+8L\sqrt rC_0)T^{\frac{1}{2}}\log(4T/\delta)
}\le\frac5{512}<\frac12.
\end{aligned}
\]
Both the nonnegative term and its conditional expectation
belong to $[0,c_{Y,T}]$, so $|Y_t|\le c_{Y,T}$.
Moreover, conditional variance is bounded by the conditional
second moment, and hence
\begin{align}
\ebb_{i_t}[Y_t^2]
&\le
\ebb_{i_t}
\left[
\left(
\frac{I_t\eta_t^2H_t}{2}
\left(
\|B_t^\top\xi_t\|_F^2+\|\xi_tA_t^\top\|_F^2
\right)
\right)^2
\right]
\nonumber\\
&\le
c_{Y,T}\frac{I_t\eta_t^2H_t}{2}
\ebb_{i_t}
\left(
\|B_t^\top\xi_t\|_F^2+\|\xi_tA_t^\top\|_F^2
\right)
\nonumber\\
&\le
\frac52c_{Y,T}I_t\sigma^2\eta_t^2
(b+8L\sqrt rC_0)T^{\frac{1}{4}}
\bigl(\|A_t\|_2^2+\|B_t\|_2^2\bigr)
\nonumber\\
&\le
\frac52c_{Y,T}\sigma^2\eta_t^2
C(b+8L\sqrt rC_0)T^{\frac{1}{4}},
\label{eq:weighted-Y-variance}
\end{align}
where we have used Eq.~\eqref{eq:weighted-noise-energy} and Eq.~\eqref{eq:weighted-local-H}.

Fix $l\in\{1,\ldots,T\}$.
Applying Lemma~\ref{lem:martingale}(b) to
$(Z_t)_{t=1}^{l}$ with $\rho=1$ gives, with probability
at least $1-\delta/(4T)$,
\begin{equation}\label{eq:weighted-Z-concentration}
\begin{aligned}
\sum_{t=1}^{l}Z_t
&\le
\frac1{c_{Z,T}}
\sum_{t=1}^{l}\ebb_{i_t}[Z_t^2]
+c_{Z,T}\log(4T/\delta)\le
\frac14\sum_{t=1}^{l}I_t\eta_t
\left(
\|B_t^\top G_t\|_F^2+\|G_tA_t^\top\|_F^2
\right)
+\frac{C_0}{2}.
\end{aligned}
\end{equation}
Denote this event by $\mathcal E_{Z,l}$.
Applying the same lemma to $(Y_t)_{t=1}^{l}$ gives,
with probability at least $1-\delta/(4T)$,
\begin{equation}\label{eq:weighted-Y-concentration}
\begin{aligned}
\sum_{t=1}^{l}Y_t
&\le
\frac1{c_{Y,T}}
\sum_{t=1}^{l}\ebb_{i_t}[Y_t^2]
+c_{Y,T}\log(4T/\delta)\le
\frac52\sigma^2C(b+8L\sqrt rC_0)T^{\frac{1}{4}}
\sum_{t=1}^{l}\eta_t^2
+\frac{C_0}{4}.
\end{aligned}
\end{equation}
Denote this event by $\mathcal E_{Y,l}$.

We now control $\zeta_t$.
By definition,  we know
\[
\|\zeta_t\|_F^2
=
I_t\eta_t^2
\left(
\|B_t^\top\xi_t\|_F^2+\|\xi_tA_t^\top\|_F^2
\right).
\]
Eqs.~\eqref{eq:eta_star}, \eqref{eq:M_t}, and
\eqref{eq:xi_mixed_F^2} yield
\begin{equation}\label{eq:weighted-zeta-range}
\begin{aligned}
\|\zeta_t\|_F
&\le2I_t\eta^\star\sqrt C\,M_t\le
2\eta^\star\sqrt C\,
(b+8L\sqrt rC_0)T^{\frac{1}{4}}\\
&\le
\frac{
\sqrt C(b+8L\sqrt rC_0)
}{
32\bigl[(b+8L\sqrt rC_0)^2+2\sigma^2\bigr]
T^{\frac{1}{2}}\log(4T/\delta)
}\\
&\le
\frac{\sqrt C}{
32(b+8L\sqrt rC_0)T^{\frac{1}{2}}\log(4T/\delta)
}\le\frac{\sqrt C}{32\log(4T/\delta)}.
\end{aligned}
\end{equation}
Similarly, Eq.~\eqref{eq:weighted-noise-energy} gives
\begin{equation}\label{eq:weighted-zeta-variance}
\begin{aligned} \sum_{t=1}^{T}\ebb_{i_t}\|\zeta_t\|_F^2 &\le \sum_{t=1}^{T} I_t\eta_t^2\bigl(\|A_t\|_2^2+\|B_t\|_2^2\bigr)\ebb_{i_t}\|\xi_t\|_F^2\le \sigma^2C\sum_{t=1}^{T}\eta_t^2 \le\sigma^2CT(\eta^\star)^2\\ &\le \frac{\sigma^2C}{4096\bigl[(b+8L\sqrt rC_0)^2+2\sigma^2\bigr]^2T^{\frac{1}{2}}\log^2(4T/\delta)} \le\frac{C}{4096\log^2(4T/\delta)}. \end{aligned}
\end{equation}
The last inequality uses $T\ge1$ and
\[
\frac{\sigma^2}{
\bigl[(b+8L\sqrt rC_0)^2+2\sigma^2\bigr]^2
}
\le
\frac1{2(b+8L\sqrt rC_0)^2}
\le1.
\]
Applying Lemma~\ref{lem:pinelis} with failure probability
$\delta/2$ gives
\begin{equation}\label{eq:weighted-zeta-concentration}
\begin{aligned}
\max_{1\le l\le T}
\left\|\sum_{t=1}^{l}\zeta_t\right\|_F
&\le
2\left(
\frac{\sqrt C}{96\log(4T/\delta)}
+
\frac{\sqrt C}{64\log(4T/\delta)}
\right)\log(4/\delta)=
\frac{5\sqrt C}{96}
\frac{\log(4/\delta)}{\log(4T/\delta)}\le\frac{5\sqrt C}{96}.
\end{aligned}
\end{equation}
Denote this event by $\mathcal E_\zeta$, and define
\[
\mathcal E
:=
\mathcal E_\zeta
\cap
\bigcap_{l=1}^{T}
\left(\mathcal E_{Z,l}\cap\mathcal E_{Y,l}\right).
\]
The union bound implies
\begin{equation}\label{eq:weighted-good-event}
\mathbb P(\mathcal E^c)
\le
\mathbb P(\mathcal E_\zeta^c)
+
\sum_{l=1}^{T}
\left[
\mathbb P(\mathcal E_{Z,l}^c)
+
\mathbb P(\mathcal E_{Y,l}^c)
\right]\le
\frac{\delta}{2}
+2T\frac{\delta}{4T}
=\delta.
\end{equation}

\textbf{Step 2: Induction on the event $\mathcal E$.}
Fix a realization in $\mathcal E$.
Whenever $I_t=1$, Eq.~\eqref{eq:weighted-local-curvature}
gives $1-\eta_tH_t/2\ge3/4$.
Furthermore, Eqs.~\eqref{eq:weighted-noise-energy} and
\eqref{eq:weighted-local-H} imply
\[
\begin{aligned}
&\frac{\eta_t^2H_t}{2}
\ebb_{i_t}
\left(
\|B_t^\top\xi_t\|_F^2+\|\xi_tA_t^\top\|_F^2
\right)\le
\frac{\eta_t^2}{2}
\left[5(b+8L\sqrt rC_0)T^{\frac{1}{4}}\right]C\sigma^2=
\frac52\sigma^2\eta_t^2
C(b+8L\sqrt rC_0)T^{\frac{1}{4}}.
\end{aligned}
\]
Substituting these bounds into
Eq.~\eqref{eq:one-step-mixed_1} yields
\begin{equation}\label{eq:weighted-descent-decomposition}
\begin{aligned}
F_S(B_{t+1}A_{t+1})
&\le
F_S(B_tA_t)
-\frac34\eta_t
\left(
\|B_t^\top G_t\|_F^2+\|G_tA_t^\top\|_F^2
\right)\\
&\quad+
Z_t+Y_t
+\frac52\sigma^2\eta_t^2
C(b+8L\sqrt rC_0)T^{\frac{1}{4}}.
\end{aligned}
\end{equation}
We also need the following bound on the total variance term:
\begin{equation}\label{eq:weighted-variance-budget}
\begin{aligned}
&5\sigma^2C(b+8L\sqrt rC_0)T^{\frac{1}{4}}
\sum_{t=1}^{T}\eta_t^2\le
5\sigma^2C(b+8L\sqrt rC_0)
T^{5/4}(\eta^\star)^2\\
&\quad\le
\frac{
5\sigma^2C(b+8L\sqrt rC_0)
}{
4096\bigl[(b+8L\sqrt rC_0)^2+2\sigma^2\bigr]^2
T^{\frac{1}{4}}\log^2(4T/\delta)
}\\
&\quad\le
\frac{
5C_0(b+8L\sqrt rC_0)\sigma^2
}{
256\bigl[(b+8L\sqrt rC_0)^2+2\sigma^2\bigr]^2
\log^2(4T/\delta)
}\\
&\quad\le
\frac{5C_0}{
512(b+8L\sqrt rC_0)\log^2(4T/\delta)
}
\le\frac{C_0}{4}.
\end{aligned}
\end{equation}
Here we have used Eq.~\eqref{eq:eta_star},
$C\le16C_0T^{\frac{1}{4}}$, and
\[
\frac{\sigma^2}{
(b+8L\sqrt rC_0)^2+2\sigma^2
}
\le\frac12,
\qquad
\frac{b+8L\sqrt rC_0}{
(b+8L\sqrt rC_0)^2+2\sigma^2
}
\le\frac1{b+8L\sqrt rC_0}.
\]

We now prove by induction that
\[
\|A_t\|_2^2+\|B_t\|_2^2\le C,
\qquad 1\le t\le T+1.
\]
The claim holds at $t=1$ because
$\|A_1\|_2^2+\|B_1\|_2^2\le C/2$.
Suppose it holds for $1\le t\le l$, where $l\le T$.
Then $I_t=1$ for every $t\le l$.
Summing Eq.~\eqref{eq:weighted-descent-decomposition}
over $t=1,\ldots,l$ and applying
Eqs.~\eqref{eq:weighted-Z-concentration} and
\eqref{eq:weighted-Y-concentration} gives
\[
\begin{aligned}
&F_S(B_{l+1}A_{l+1})
+\frac34\sum_{t=1}^{l}\eta_t
\left(
\|B_t^\top G_t\|_F^2+\|G_tA_t^\top\|_F^2
\right)\\
&\quad\le
F_S(B_1A_1)
+\sum_{t=1}^{l}Z_t+\sum_{t=1}^{l}Y_t
+\frac52\sigma^2C(b+8L\sqrt rC_0)T^{\frac{1}{4}}
\sum_{t=1}^{l}\eta_t^2\\
&\quad\le
F_S(B_1A_1)
+\frac14\sum_{t=1}^{l}\eta_t
\left(
\|B_t^\top G_t\|_F^2+\|G_tA_t^\top\|_F^2
\right)
+\frac{3C_0}{4}+
5\sigma^2C(b+8L\sqrt rC_0)T^{\frac{1}{4}}
\sum_{t=1}^{l}\eta_t^2\\
&\quad\le
F_S(B_1A_1)
+\frac14\sum_{t=1}^{l}\eta_t
\left(
\|B_t^\top G_t\|_F^2+\|G_tA_t^\top\|_F^2
\right)
+C_0.
\end{aligned}
\]
The last inequality follows from
$\sum_{t=1}^{l}\eta_t^2\le\sum_{t=1}^{T}\eta_t^2$
and Eq.~\eqref{eq:weighted-variance-budget}. Since $F_S(B_1A_1)= J_S(B_1, A_1)\le f_0\le C_0$,
rearranging yields
\[
\begin{aligned}
F_S(B_{l+1}A_{l+1})
+\frac12\sum_{t=1}^{l}\eta_t
\left(
\|B_t^\top G_t\|_F^2+\|G_tA_t^\top\|_F^2
\right)
&\le J_S(B_1,A_1)+C_0\le2C_0.
\end{aligned}
\]
Since $F_S$ is nonnegative, we know
\begin{equation}\label{eq:weighted-prefix-gradient}
\sum_{t=1}^{l}\eta_t\|\nabla J_S(B_t,A_t)\|_F^2
=
\sum_{t=1}^{l}\eta_t
\left(
\|B_t^\top G_t\|_F^2+\|G_tA_t^\top\|_F^2
\right)\le4C_0.
\end{equation}
Substituting $g_t=G_t+\xi_t$ into
Eq.~\eqref{LoRA-SGD} gives
\[
\begin{aligned}
A_{t+1}-A_t
&=-\eta_tB_t^\top G_t-\eta_tB_t^\top\xi_t,\quad
B_{t+1}-B_t
=-\eta_tG_tA_t^\top-\eta_t\xi_tA_t^\top.
\end{aligned}
\]
Summing these identities over $t=1,\ldots,l$ yields
\[
\begin{aligned}
A_{l+1}-A_1
&=
-\sum_{t=1}^{l}\eta_tB_t^\top G_t
-\sum_{t=1}^{l}\eta_tB_t^\top\xi_t,\quad
B_{l+1}-B_1
=
-\sum_{t=1}^{l}\eta_tG_tA_t^\top
-\sum_{t=1}^{l}\eta_t\xi_tA_t^\top.
\end{aligned}
\]
Because $I_t=1$ for $t\le l$, the definition of $\zeta_t$
implies
\begin{equation}\label{eq:zeta_Fnorm}
\Big\|
\sum_{t=1}^{l}\eta_t
\bigl(\xi_tA_t^\top,B_t^\top\xi_t\bigr)
\Big\|_F=
\Big(
\Big\|\sum_{t=1}^{l}\eta_t\xi_tA_t^\top\Big\|_F^2
+
\Big\|\sum_{t=1}^{l}\eta_tB_t^\top\xi_t\Big\|_F^2
\Big)^{\frac{1}{2}}=
\Big\|\sum_{t=1}^{l}\zeta_t\Big\|_F.
\end{equation}
Since
$
\nabla J_S(B_t,A_t)
=
\bigl(G_tA_t^\top,B_t^\top G_t\bigr)
$, by triangle and Cauchy-Schwarz inequality,
we obtain
\[
\begin{aligned}
&\|(B_{l+1},A_{l+1})-(B_1,A_1)\|_F=
\Big\|
-\sum_{t=1}^{l}\eta_t
\bigl(G_tA_t^\top,B_t^\top G_t\bigr)
-\sum_{t=1}^{l}\eta_t
\bigl(\xi_tA_t^\top,B_t^\top\xi_t\bigr)
\Big\|_F\\
&\le
\Big\|
\sum_{t=1}^{l}\eta_t
\bigl(G_tA_t^\top,B_t^\top G_t\bigr)
\Big\|_F
+
\Big\|
\sum_{t=1}^{l}\eta_t
\bigl(\xi_tA_t^\top,B_t^\top\xi_t\bigr)
\Big\|_F=
\Big\|
\sum_{t=1}^{l}\eta_t\nabla J_S(B_t,A_t)
\Big\|_F
+
\Big\|\sum_{t=1}^{l}\zeta_t\Big\|_F\\
&\leq 
\sum_{t=1}^{l}\eta_t
\|\nabla J_S(B_t,A_t)\|_F
+
\Big\|\sum_{t=1}^{l}\zeta_t\Big\|_F.
\end{aligned}
\]
The Cauchy--Schwarz inequality and
Eq.~\eqref{eq:weighted-prefix-gradient} give
\[
\begin{aligned}
\sum_{t=1}^{l}\eta_t\|\nabla J_S(B_t,A_t)\|_F
&\le
\left(\sum_{t=1}^{l}\eta_t\right)^{\frac{1}{2}}
\left(
\sum_{t=1}^{l}\eta_t
\|\nabla J_S(B_t,A_t)\|_F^2
\right)^{\frac{1}{2}}\le\sqrt{4C_0T\eta^\star}\\
&\le
\left(
\frac{C_0T^{\frac{1}{4}}}{16\bigl[(b+8L\sqrt rC_0)^2+2\sigma^2\bigr]
\log(4T/\delta)}\right)^{\frac{1}{2}}\le\frac{T^{1/8}}{32L\sqrt{rC_0}\sqrt{\log(4T/\delta)}}\\
&\le
\frac{T^{1/8}}{32L\sqrt r}
\le\frac{\sqrt C}{32}.
\end{aligned}
\]
Here we have used
$(b+8L\sqrt rC_0)^2\ge64L^2rC_0^2$ and $C\ge T^{\frac{1}{4}}$.
Combining this estimate with
Eq.~\eqref{eq:weighted-zeta-concentration}, we obtain
\[
\begin{aligned}
\|(B_{l+1},A_{l+1})-(B_1,A_1)\|_F
&\le
\frac{\sqrt C}{32}+\frac{5\sqrt C}{96}=\frac{\sqrt C}{12}.
\end{aligned}
\]
Finally, the triangle inequality and
$\|\cdot\|_2\le\|\cdot\|_F$ imply
\begin{equation}\label{eq:factor_growth_mixed}
\begin{aligned}
\sqrt{\|A_{l+1}\|_2^2+\|B_{l+1}\|_2^2}
&\le
\sqrt{\|A_1\|_2^2+\|B_1\|_2^2}+
\sqrt{
\|A_{l+1}-A_1\|_2^2
+
\|B_{l+1}-B_1\|_2^2
}\\
&\le
\sqrt{\|A_1\|_2^2+\|B_1\|_2^2}
+
\|(B_{l+1},A_{l+1})-(B_1,A_1)\|_F\\
&\le
\sqrt{\frac C2}+\frac{\sqrt C}{12}\le
\left(\frac34+\frac1{12}\right)\sqrt C
<\sqrt C.
\end{aligned}
\end{equation}
This closes the induction and proves
Eq.~\eqref{eq:weighted-factor-conclusion}.
Taking $l=T$ in Eq.~\eqref{eq:weighted-prefix-gradient}
proves Eq.~\eqref{eq:SGD-weighted-gradient}.
Both conclusions hold on $\mathcal E$, whose probability
is at least $1-\delta$ by
Eq.~\eqref{eq:weighted-good-event}.
\end{proof}

\begin{proof}[Proof of Theorem~\ref{thm:SGD-general}]
Under the setting of Lemma~\ref{lem:SGD-weighted-gradient-fatcor-growth}, Eq.~\eqref{eq:SGD-weighted-gradient} implies
there exists an event $\mathcal E$ with $\pbb(\mathcal E)\ge 1-\delta$ on which
\[
\sum_{t=1}^T \eta_t \|\nabla J_S(B_t, A_t)\|_F^2\le 4C_0
\]
It follows that
\begin{align*}
&\frac{1}{64\bigl[(b+8L\sqrt r\,C_0)^2+2\sigma^2\bigr]
T^{\frac{3}{4}}\log(4T/\delta)}
\sum_{t=1}^T\left(
\|B_t^\top G_t\|_F^2
+\|G_t A_t^\top\|_F^2
\right)
\le4C_0.
\end{align*}
Consequently, we know
\[
\frac{1}{T}\sum_{t=1}^T\left(
\|B_t^\top G_t\|_F^2
+\|G_t A_t^\top\|_F^2
\right)\le \frac{
256C_0\bigl[(b+8L\sqrt r\,C_0)^2+2\sigma^2\bigr]
\log\frac{4T}{\delta}}
{T^{\frac{1}{4}}}\lesssim \frac{C_0(b^2+rL^2C_0^2+\sigma^2)\log\frac{4T}{\delta}}{T^{\frac{1}{4}}}.
\]
This completes the proof.
\end{proof}

\subsubsection{Proof of Theorem~\ref{thm:SGD-faster}}

The following inequality provides an upper bound on the probability that the sum of bounded independent random variables deviates from its expected value with certain amount.

\begin{lemma}[Hoeffding’s inequality]\label{lem:hoeffding}
Let $X_1,\ldots, X_N$  be independent real-valued random variables satisfying $a_i \le X_i \le b_i$ almost surely. Write $\overline X= N^{-1}\sum_{i=1}^N X_i$. Then, for every $u>0$,
\begin{align*}
\mathbb{P}(\overline{X} - \mathbb{E}\overline{X} \ge u) &\le \exp \left( - \frac{2N^2u^2}{\sum_{i=1}^N (b_i - a_i)^2} \right), \quad
\mathbb{P}(\overline{X} - \mathbb{E}\overline{X} \le -u) \le \exp \left( - \frac{2N^2u^2}{\sum_{i=1}^N (b_i - a_i)^2} \right).
\end{align*}
\end{lemma}

\begin{proof}[Proof of Lemma~\ref{lem:factor-decomposition}]
By triangle inequality, we know
\begin{align*}
\|A\|_2^4 &= \|A^\top AA^\top A\|_2
= \|(BA)^\top (BA)+A^\top (AA^\top-B^\top B)A\|_2\\
&\le \|BA\|_2^2+\|A\|_2^2\|AA^\top -B^\top B\|_2.
\end{align*}
From the standard inequality that $x^2\leq ax+b$ implies $x\leq a+\sqrt{b}$ ($a,b\geq0$), we know
\[
\|A\|_2^2\leq \|AA^\top-B^\top B\|_2+\|BA\|_2.
\]
Similarly,
$
\|B\|_2^2\le \|AA^\top -B^\top B\|_2+\|BA\|_2.
$ 
Adding the two bounds proves
\[
\|A\|_2^2+\|B\|_2^2\le 2\left(\|BA\|_2+\|AA^\top -B^\top B\|_2\right).
\]
This completes the proof.
\end{proof}

\begin{proof}[Proof of Lemma~\ref{lem:loss-gap}]
Note that $\epsilon(z) = \min_{W \in \mathcal{K}}(f(W; z) - f(B_1 A_1; z))$ is measurable because $\mathcal{K}$ is compact (hence separable) and $W \mapsto f(W; z)$ is continuous.
Since the initialization belongs to its own sublevel set,
Assumption~\ref{ass:sublevel} gives
$
\|B_1A_1\|_F
\le\sqrt r\,\|B_1A_1\|_2
\le\sqrt r\,\kappa<R.
$
For $W\in\mathcal K$ and $\lambda\in[0,1]$, write
$W_\lambda=(1-\lambda)B_1A_1+\lambda W$.
The triangle inequality gives
\[
\|W_\lambda\|_F
\le(1-\lambda)\|B_1A_1\|_F+\lambda\|W\|_F
\le R.
\]
By $L$-smoothness of $f$,
\[
\begin{aligned}
\|\nabla f(W_\lambda;z)\|_F
&\le\|\nabla f(0;z)\|_F
+\|\nabla f(W_\lambda;z)-\nabla f(0;z)\|_F\le b+L\|W_\lambda\|_F
\le b+LR.
\end{aligned}
\]
Consequently,
\[
\begin{aligned}
|f(W;z)-f(B_1A_1;z)|
&=\left|\int_0^1
\langle\nabla f(W_\lambda;z),W-B_1A_1\rangle_F
\,d\lambda\right|\le(b+LR)\|W-B_1A_1\|_F\\
&\le(b+LR)\bigl(\|W\|_F+\|B_1A_1\|_F\bigr)
\le2R(b+LR).
\end{aligned}
\]
Thus $0<\epsilon(z)\le2R(b+LR)$ almost surely.
Since
$
\{\epsilon(z)>0\}
=\bigcup_{k=1}^{\infty}\{\epsilon(z)\ge1/k\}
$
has probability one, at least one $k$ satisfies
$\pbb_{z}(\epsilon(z)\ge1/k)>0$.
It follows that
\begin{equation}\label{eq:eplison}
0<
\frac{1}{2k}\pbb_{z}(\epsilon(z)\ge1/k)
\le\frac12\ebb_{z}\!
\left[\epsilon(z)\ibb_{\{\epsilon(z)\ge1/k\}}\right]\le\frac12\ebb_{z}[\epsilon(z)]
=:\epsilon
\le R(b+LR).
\end{equation}
    
\end{proof}

\begin{proof}[Proof of Theorem~\ref{thm:SGD-faster}]
Set
\begin{equation}\label{eq:fast-C}
C=2\bigl(\kappa+\|A_1A_1^\top-B_1^\top B_1\|_2+2\bigr),
\qquad R=\sqrt r\,(\kappa+1).
\end{equation}
For $S=\{z_1,\ldots,z_N\}$ and every $W\in\mathcal K$,
$f(W;z_i)-f(B_1A_1;z_i)\ge\epsilon(z_i)$.
Averaging and taking the minimum over $\mathcal K$ yields
\[
\min_{W\in\mathcal K}
\bigl[F_S(W)-F_S(B_1A_1)\bigr]
\ge\frac1N\sum_{i=1}^N\epsilon(z_i).
\]
By Lemma~\ref{lem:loss-gap},
the variables $\epsilon(z_i)$ are independent, lie in
$[0,2R(b+LR)]$ almost surely, and have mean $2\epsilon$.
Lemma~\ref{lem:hoeffding} therefore gives
\[
\begin{aligned}
\pbb_S\!\left(
\frac1N\sum_{i=1}^N\epsilon(z_i)\le\epsilon
\right)
&=\pbb_S\!\left(
\frac1N\sum_{i=1}^N
\bigl[\epsilon(z_i)-2\epsilon\bigr]\le-\epsilon
\right)\le\exp\!\left(-\frac{N\epsilon^2}{2R^2(b+LR)^2}\right)
\le\frac{\delta}{2},
\end{aligned}
\]
where the last inequality uses
$N\ge2R^2(b+LR)^2\epsilon^{-2}\log(2/\delta)$.
Hence, with probability at least $1-\delta/2$ over $S$,
\begin{equation}\label{eq:fast-sample-gap}
\min_{W\in\mathcal K}
\bigl[F_S(W)-F_S(B_1A_1)\bigr]
\ge\frac1N\sum_{i=1}^N\epsilon(z_i)
\ge\epsilon>0.
\end{equation}

Choose $\eta_0>0$, such that
\begin{equation}\label{eq:eta_0}
\eta_0 C\bigl([b+L\sqrt r\,(\kappa+1)]^2+\sigma^2\bigr)
<\min\{1/16,\epsilon/3\},
\end{equation}
and take $\eta_t=\eta_0/(\sqrt T\log(4/\delta))$ as in
Eq.~\eqref{eq:eta_t_fast}. Now we apply the similar procedure as the proof of Lemma~\ref{lem:SGD-weighted-gradient-fatcor-growth}.

\textbf{Step 1: Martingale concentration.}
Let $\xi_t=g_t-G_t$ and define
\[
I_t=\ibb\!\left\{
\|B_tA_t\|_2<\kappa+1,\quad
\|A_tA_t^\top-B_t^\top B_t\|_2
\le\|A_1A_1^\top-B_1^\top B_1\|_2+1
\right\}.
\]
By Lemma~\ref{lem:factor-decomposition}, whenever $I_t=1$,
\[
\|A_t\|_2^2+\|B_t\|_2^2\le C,
\qquad
\|B_tA_t\|_F\le\sqrt r\,\|B_tA_t\|_2
\le\sqrt r\,(\kappa+1).
\]
On this event, the bounds in
Lemma~\ref{lem:SGD-one-step-descent} give
$\|g_t\|_F,\|G_t\|_F\le M_t=b+L\|B_tA_t\|_F
\le b+L\sqrt r\,(\kappa+1)$ and $\|\xi_t\|_F\le2M_t$.
Since $C\ge4$, $b+L\sqrt r\,(\kappa+1)\ge L\ge1$,
and $\log(4/\delta)\ge\log4$, Eq.~\eqref{eq:eta_0} implies
\begin{align}
\eta_tM_t
&\le\frac{\eta_0[b+L\sqrt r\,(\kappa+1)]}{\log4}
\le\frac{1}{16C[b+L\sqrt r\,(\kappa+1)]\log4}
\le1,
\label{eq:fast-eta_tM_t}\\
H_t
&=M_t+L(1+\eta_tM_t/2)^2
(\|A_t\|_2^2+\|B_t\|_2^2)\notag\\
&\le b+L\sqrt r\,(\kappa+1)+\frac94LC
\le3C[b+L\sqrt r\,(\kappa+1)]^2,
\label{eq:H_t_fast}\\
\eta_tH_t
&\le\frac{3\eta_0C[b+L\sqrt r\,(\kappa+1)]^2}{\log4}
\le\frac{3}{16\log4}<\frac12.
\label{eq:fast-eta_tH_t}
\end{align}
Define
\[
Z_t=-I_t\eta_t(1-\eta_tH_t)
\bigl(
\langle B_t^\top G_t,B_t^\top\xi_t\rangle
+\langle G_tA_t^\top,\xi_tA_t^\top\rangle
\bigr).
\]

On $\{I_t=1\}$, the matrix inequality $\|AB\|_F\le\|A\|_2\|B\|_F $ gives
\begin{align}
\|B_t^\top G_t\|_F^2+\|G_tA_t^\top\|_F^2
&\le(\|B_t\|_2^2+\|A_t\|_2^2)\|G_t\|_F^2
\le C[b+L\sqrt r\,(\kappa+1)]^2,
\label{eq:fast-grad_F^2}\\
\|B_t^\top\xi_t\|_F^2+\|\xi_tA_t^\top\|_F^2
&\le(\|B_t\|_2^2+\|A_t\|_2^2)\|\xi_t\|_F^2
\le4C[b+L\sqrt r\,(\kappa+1)]^2.
\label{eq:fast-xi_mixed_F^2}
\end{align}
Cauchy--Schwarz inequality and Eq.~\eqref{eq:fast-eta_tH_t} yield
\begin{equation}\label{eq:fast-Z_t}
\begin{aligned}
|Z_t|
&\le I_t\eta_t|1-\eta_tH_t|
\bigl(
\|B_t^\top G_t\|_F\|B_t^\top\xi_t\|_F
+\|G_tA_t^\top\|_F\|\xi_tA_t^\top\|_F
\bigr)\\
&\le I_t\eta_t
\bigl(\|B_t^\top G_t\|_F^2+\|G_tA_t^\top\|_F^2\bigr)^{1/2}
\bigl(\|B_t^\top\xi_t\|_F^2+\|\xi_tA_t^\top\|_F^2\bigr)^{1/2}\\
&\le2I_t\eta_t C[b+L\sqrt r\,(\kappa+1)]^2\le\frac{2\eta_0C[b+L\sqrt r\,(\kappa+1)]^2}
{\sqrt T\log(4/\delta)}.
\end{aligned}
\end{equation}
Here the bound also holds when $I_t=0$, since then $Z_t=0$.
By Assumption~\ref{ass:variance}, on $\{I_t=1\}$,
\begin{equation}\label{eq:fast-weighted-noise-energy}
\ebb_{i_t}\!\left[
\|B_t^\top\xi_t\|_F^2+\|\xi_tA_t^\top\|_F^2
\right]
\le C\,\ebb_{i_t}\|\xi_t\|_F^2
\le C\sigma^2.
\end{equation}
Combining this with Eq.~\eqref{eq:fast-grad_F^2} gives
\begin{align*}
\ebb_{i_t}[Z_t^2]
&\le I_t\eta_t^2
\bigl(\|B_t^\top G_t\|_F^2+\|G_tA_t^\top\|_F^2\bigr)
\ebb_{i_t}\!\left[
\|B_t^\top\xi_t\|_F^2+\|\xi_tA_t^\top\|_F^2
\right]\\
&\le I_t\eta_t^2C\sigma^2
\bigl(\|B_t^\top G_t\|_F^2+\|G_tA_t^\top\|_F^2\bigr)
\le\eta_t^2C^2\sigma^2(b+L\sqrt r\,(\kappa+1))^2.
\end{align*}
Since $\sum_{t=1}^T\eta_t^2=\eta_0^2/\log^2(4/\delta)$, we know
\begin{equation}\label{eq:fast-var-Z_t}
\sum_{t=1}^T\ebb_{i_t}[Z_t^2]
\le
\left(
\frac{\eta_0C\sigma[b+L\sqrt r\,(\kappa+1)]}
{\log(4/\delta)}
\right)^2.
\end{equation}
Applying Lemma~\ref{lem:pinelis} with failure probability
$\delta/2$ and the bounds in Eqs.~\eqref{eq:fast-Z_t}
and~\eqref{eq:fast-var-Z_t} gives an event $\mathcal E$
satisfying $\pbb(\mathcal E\mid S)\ge1-\delta/2$, on which
\begin{equation}\label{eq:fast-high-prob}
\begin{aligned}
\max_{1\le l\le T}\left|\sum_{t=1}^l Z_t\right|
&\le2\left(
\frac{2\eta_0C[b+L\sqrt r\,(\kappa+1)]^2}
{3\sqrt T\log(4/\delta)}
+\frac{\eta_0C\sigma[b+L\sqrt r\,(\kappa+1)]}
{\log(4/\delta)}
\right)\log\frac4\delta\\
&=2\eta_0C\left(
\frac{2[b+L\sqrt r\,(\kappa+1)]^2}{3\sqrt T}
+\sigma[b+L\sqrt r\,(\kappa+1)]
\right)\\
&\le2\eta_0C
\bigl([b+L\sqrt r\,(\kappa+1)]^2+\sigma^2\bigr).
\end{aligned}
\end{equation}
The last inequality uses $T\ge1$ and
$\sigma[b+L\sqrt r\,(\kappa+1)]
\le\sigma^2+[b+L\sqrt r\,(\kappa+1)]^2/4$.

\textbf{Step 2: Induction on $\mathcal E$.}
Fix a sample $S$ satisfying Eq.~\eqref{eq:fast-sample-gap}. Conditioned on this $S$,
take a realization in $\mathcal E$.
When $I_t=1$, Eq.~\eqref{eq:decomp_Z} of
Lemma~\ref{lem:SGD-martingale-decomp} gives
\begin{equation}\label{eq:fast-decomp}
\begin{aligned}
F_S(B_{t+1}A_{t+1})+\eta_t\|\nabla J_S(B_t,A_t)\|_F^2
&\le F_S(B_tA_t)+Z_t\\
&\quad+\frac{\eta_t^2H_t}{2}
\bigl(
\|\nabla J_S(B_t,A_t)\|_F^2
+\|B_t^\top\xi_t\|_F^2+\|\xi_tA_t^\top\|_F^2
\bigr)\\
&\le F_S(B_tA_t)+Z_t
+\frac{15}{2}\eta_t^2C^2[b+L\sqrt r\,(\kappa+1)]^4.
\end{aligned}
\end{equation}
Here
$\|\nabla J_S(B_t,A_t)\|_F^2
=\|B_t^\top G_t\|_F^2+\|G_tA_t^\top\|_F^2$,
and the last inequality follows from
Eqs.~\eqref{eq:H_t_fast}, \eqref{eq:fast-grad_F^2},
and~\eqref{eq:fast-xi_mixed_F^2},
with coefficient $3(1+4)/2=15/2$.

We prove that, for every $1\le t\le T+1$,
\begin{equation}\label{eq:faster-opt-induction}
\|B_tA_t\|_2<\kappa+1,
\qquad
\|A_tA_t^\top-B_t^\top B_t\|_2
\le\|A_1A_1^\top-B_1^\top B_1\|_2+1.
\end{equation}
The claim holds at $t=1$, since $\|B_1A_1\|_2\le\kappa$.
Suppose it holds for $1\le t\le l$, where $l\le T$.
Then $I_t=1$ for every $t\le l$.
The accumulated quadratic remainder satisfies
\begin{align}
\frac{15}{2}C^2[b+L\sqrt r\,(\kappa+1)]^4
\sum_{t=1}^T\eta_t^2
&=\frac{15\eta_0^2C^2[b+L\sqrt r\,(\kappa+1)]^4}
{2\log^2(4/\delta)}\notag\\
&\le\frac{15}{2(\log4)^2}
\bigl\{\eta_0C([b+L\sqrt r\,(\kappa+1)]^2+\sigma^2)\bigr\}^2
\label{eq:fast_sum_eta_t-1}\\
&\le\frac{15}{32(\log4)^2}
\eta_0C\bigl([b+L\sqrt r\,(\kappa+1)]^2+\sigma^2\bigr)
\label{eq:fast_sum_eta_t-2}\\
&\le\eta_0C
\bigl([b+L\sqrt r\,(\kappa+1)]^2+\sigma^2\bigr),
\label{eq:fast_sum_eta_t-3}
\end{align}
where Eq.~\eqref{eq:fast_sum_eta_t-2} uses
Eq.~\eqref{eq:eta_0}, and Eq.~\eqref{eq:fast_sum_eta_t-3}
uses $15/[32(\log4)^2]<1$.
This full-sum estimate bounds every partial sum.
Summing Eq.~\eqref{eq:fast-decomp} over $t=1,\ldots,l-1$
and using Eq.~\eqref{eq:fast-high-prob} gives
\begin{equation}\label{eq:fast-recursive}
\begin{aligned}
F_S(B_lA_l)
+\sum_{t=1}^{l-1}\eta_t\|\nabla J_S(B_t,A_t)\|_F^2
&\le F_S(B_1A_1)+\sum_{t=1}^{l-1}Z_t+\frac{15}{2}C^2[b+L\sqrt r\,(\kappa+1)]^4
\sum_{t=1}^{l-1}\eta_t^2\\
&\le F_S(B_1A_1)
+3\eta_0C\bigl([b+L\sqrt r\,(\kappa+1)]^2+\sigma^2\bigr).
\end{aligned}
\end{equation}
To control the imbalance at $l+1$, expand both Gram matrices
using Eq.~\eqref{LoRA-SGD}:
\begin{align*}
A_{t+1}A_{t+1}^\top
&=(A_t-\eta_tB_t^\top g_t)
(A_t^\top-\eta_tg_t^\top B_t)=A_tA_t^\top-\eta_tA_tg_t^\top B_t
-\eta_tB_t^\top g_tA_t^\top
+\eta_t^2B_t^\top g_tg_t^\top B_t,\\
B_{t+1}^\top B_{t+1}
&=(B_t^\top-\eta_tA_tg_t^\top)
(B_t-\eta_tg_tA_t^\top)=B_t^\top B_t-\eta_tB_t^\top g_tA_t^\top
-\eta_tA_tg_t^\top B_t
+\eta_t^2A_tg_t^\top g_tA_t^\top.
\end{align*}
Subtracting cancels the first-order terms:
\[
\begin{aligned}
A_{t+1}A_{t+1}^\top-B_{t+1}^\top B_{t+1}
&=A_tA_t^\top-B_t^\top B_t+\eta_t^2
\bigl(B_t^\top g_tg_t^\top B_t
-A_tg_t^\top g_tA_t^\top\bigr).
\end{aligned}
\]
For $t\le l$, the triangle inequality and the induction hypothesis give
\begin{align*}
&\|A_{t+1}A_{t+1}^\top-B_{t+1}^\top B_{t+1}\|_2
-\|A_tA_t^\top-B_t^\top B_t\|_2\\
&\le\eta_t^2
\|B_t^\top g_tg_t^\top B_t-A_tg_t^\top g_tA_t^\top\|_2\le\eta_t^2
\bigl(\|B_t^\top g_t\|_2^2+\|g_tA_t^\top\|_2^2\bigr)\\
&\le\eta_t^2(\|B_t\|_2^2+\|A_t\|_2^2)\|g_t\|_F^2\le\eta_t^2C[b+L\sqrt r\,(\kappa+1)]^2.
\end{align*}
Telescoping over $t=1,\ldots,l$ yields
\[
\begin{aligned}
\|A_{l+1}A_{l+1}^\top-B_{l+1}^\top B_{l+1}\|_2
&\le\|A_1A_1^\top-B_1^\top B_1\|_2+C[b+L\sqrt r\,(\kappa+1)]^2
\sum_{t=1}^l\eta_t^2.
\end{aligned}
\]
By Eq.~\eqref{eq:eta_0},
\[
\begin{aligned}
C[b+L\sqrt r\,(\kappa+1)]^2\sum_{t=1}^l\eta_t^2
&\le
\frac{\eta_0^2C[b+L\sqrt r\,(\kappa+1)]^2}{(\log4)^2}<
\frac{1}{256C[b+L\sqrt r\,(\kappa+1)]^2(\log4)^2}
<1.
\end{aligned}
\]
Therefore,
\begin{equation}\label{eq:fast-induction-1}
\|A_{l+1}A_{l+1}^\top-B_{l+1}^\top B_{l+1}\|_2
\le\|A_1A_1^\top-B_1^\top B_1\|_2+1.
\end{equation}

To control the product, consider the continuous path
\[
W(s)=(B_l-s\eta_lg_lA_l^\top)
(A_l-s\eta_lB_l^\top g_l),
\qquad 0\le s\le1.
\]
It joins $B_lA_l$ to $B_{l+1}A_{l+1}$ and has rank at most $r$
for every $s\in[0,1]$.
Applying Lemma~\ref{lem:SGD-one-step-descent}
with step size $s\eta_l$ gives
\[
\begin{aligned}
F_S(W(s))\le q(s)
&:=F_S(B_lA_l)-s\eta_l
\bigl(
\langle B_l^\top G_l,B_l^\top g_l\rangle
+\langle G_lA_l^\top,g_lA_l^\top\rangle
\bigr)+\frac{s^2\eta_l^2H_l}{2}
\bigl(\|B_l^\top g_l\|_F^2+\|g_lA_l^\top\|_F^2\bigr).
\end{aligned}
\]
Indeed, replacing $\eta_l$ by $s\eta_l$ can only decrease
the curvature bound $H_l$.
The coefficient of $s^2$ is nonnegative, so $q$ is convex and
$q(s)\le(1-s)q(0)+sq(1)$.
At $s=0$, $q(0)=F_S(B_lA_l)$ is bounded by
Eq.~\eqref{eq:fast-recursive}.
At $s=1$, using $I_l=1$ and substituting $g_l=G_l+\xi_l$ gives
\[
\begin{aligned}
q(1)-F_S(B_lA_l)+\eta_l\|\nabla J_S(B_l,A_l)\|_F^2
&=Z_l+\frac{\eta_l^2H_l}{2}
\bigl(
\|\nabla J_S(B_l,A_l)\|_F^2
+\|B_l^\top\xi_l\|_F^2+\|\xi_lA_l^\top\|_F^2
\bigr)\\
&\le Z_l+\frac{15}{2}\eta_l^2C^2
[b+L\sqrt r\,(\kappa+1)]^4.
\end{aligned}
\]
Adding this to the first inequality in
Eq.~\eqref{eq:fast-recursive} extends both sums
from $l-1$ to $l$:
\[
\begin{aligned}
q(1)+\sum_{t=1}^l\eta_t\|\nabla J_S(B_t,A_t)\|_F^2
&\le F_S(B_1A_1)+\sum_{t=1}^l Z_t+\frac{15}{2}C^2[b+L\sqrt r\,(\kappa+1)]^4
\sum_{t=1}^l\eta_t^2\\
&\le F_S(B_1A_1)
+3\eta_0C\bigl([b+L\sqrt r\,(\kappa+1)]^2+\sigma^2\bigr),
\end{aligned}
\]
where the last step uses Eqs.~\eqref{eq:fast-high-prob}
and~\eqref{eq:fast_sum_eta_t-3}.
Dropping the nonnegative weighted gradient sums
and using convexity of $q$, we obtain
\begin{equation}\label{eq:fast-path-bound}
\begin{aligned}
F_S(W(s))
&\le q(s)\le\max\{q(0),q(1)\}\le F_S(B_1A_1)
+3\eta_0C\bigl([b+L\sqrt r\,(\kappa+1)]^2+\sigma^2\bigr)\\
&<F_S(B_1A_1)+\epsilon
\le\min_{W\in\mathcal K}F_S(W),
\qquad 0\le s\le1.
\end{aligned}
\end{equation}
The last line follows from Eqs.~\eqref{eq:eta_0}
and~\eqref{eq:fast-sample-gap}.
If $\|W(1)\|_2\ge\kappa+1$, then
$\|W(0)\|_2<\kappa+1$ and continuity gives some
$s^\star\in(0,1]$ with $\|W(s^\star)\|_2=\kappa+1$.
Since $\operatorname{rank}(W(s^\star))\le r$,
we have $W(s^\star)\in\mathcal K$ and therefore
$F_S(W(s^\star))\ge\min_{W\in\mathcal K}F_S(W)$,
contradicting Eq.~\eqref{eq:fast-path-bound}.
Thus $\|B_{l+1}A_{l+1}\|_2<\kappa+1$.
Together with Eq.~\eqref{eq:fast-induction-1},
this completes the induction.

We have proved that $I_t=1$ for every $t=1,\ldots,T+1$
on $\mathcal E$.
Summing Eq.~\eqref{eq:fast-decomp} through $T$,
dropping the nonnegative terminal loss, and applying
Eqs.~\eqref{eq:fast-high-prob}, \eqref{eq:fast_sum_eta_t-3},
and~\eqref{eq:eta_0} gives
\[
\begin{aligned}
\sum_{t=1}^T\eta_t\|\nabla J_S(B_t,A_t)\|_F^2
&\le F_S(B_1A_1)+\sum_{t=1}^T Z_t+\frac{15}{2}C^2[b+L\sqrt r\,(\kappa+1)]^4
\sum_{t=1}^T\eta_t^2\\
&\le F_S(B_1A_1)
+3\eta_0C\bigl([b+L\sqrt r\,(\kappa+1)]^2+\sigma^2\bigr)\le F_S(B_1A_1)+\frac{3}{16}\le f_0+\frac{3}{16}.
\end{aligned}
\]
Substituting $\eta_t=\eta_0/(\sqrt T\log(4/\delta))$ yields
\[
\frac1T\sum_{t=1}^T\|\nabla J_S(B_t,A_t)\|_F^2
\le
\frac{\bigl(f_0+3/16\bigr)\log(4/\delta)}
{\eta_0\sqrt T}.
\]
Moreover, Eq.~\eqref{eq:faster-opt-induction} and
Lemma~\ref{lem:factor-decomposition} give
$\|A_t\|_2^2+\|B_t\|_2^2\le C$ for every $t\le T+1$.

Finally, Eq.~\eqref{eq:fast-sample-gap} holds with probability
at least $1-\delta/2$ over $S$, and
$\pbb(\mathcal E\mid S)\ge1-\delta/2$ for every such sample.
Taking expectation over $S$, both events hold with probability
at least $(1-\delta/2)^2\ge1-\delta$.
This completes the proof.
\end{proof}

\subsection{Proofs of the Population Stationarity Guarantees of LoRA}
\begin{proof}[Proof of Theorem~\ref{thm:excess_risk}]
For any sample $S$,
applying Lemma~\ref{lem:SGD-weighted-gradient-fatcor-growth} with failure probability $\delta/2$ yields an event $\mathcal{E}_{opt}$ satisfying $\pbb(\mathcal E_{opt}^c|S)\le \delta/2$, on which
\[
\sum_{t=1}^T\eta_t \|\nabla J_S(B_t, A_t)\|_F^2\le 4C_0, \quad \max_{1\le t\le T+1}(\|A_t\|_2^2+\|B_t\|_2^2)\le C.
\]

It follows that
\begin{equation}\label{eq:excess_opt}
\frac{1}{T} \sum_{t=1}^T \|\nabla J_S(B_t, A_t)\|_F^2 \lesssim \frac{C_0 [(b + 8L\sqrt{r} C_0)^2 + 2\sigma^2] \log(8T/\delta)}{T^{\frac{1}{4}}}.
\end{equation}
Applying Theorem~\ref{thm:uniform-convergence} with $\delta/2$ yields an event $\mathcal E_{gen}$, on which, for any $(B, A)\in \mathcal H_{C, R}$,
\begin{equation}\label{eq:excess_local_class}
\|\nabla J(B, A) - \nabla J_S(B, A)\|_F^2 \lesssim \frac{V_S(B, A)}{N} (\Gamma_{C,R} + \log\frac{8}{\delta}) + \frac{C(b + LR)^2}{N^2} (\Gamma_{C,R} + \log\frac{8}{\delta})^2,
\end{equation}
where we have used $(a+b)^2\le 2a^2+2b^2$. The joint probability of two events satisfies
\[
\mathbb{P}(\mathcal{E}_{opt} \cap \mathcal{E}_{gen})
\ge 1 - \mathbb{P}_S(\mathcal{E}_{gen}^c) - \mathbb{P}(\mathcal{E}_{opt}^c)= 1 - \mathbb{P}_S(\mathcal{E}_{gen}^c) - \mathbb{E}_S[\mathbb{P}(\mathcal{E}_{opt}^c \mid S)] \ge 1 - \delta.
\]

Now we control the second moment, recall that
\begin{align}
& V_S(B_t, A_t) = \frac{1}{N} \sum_{i=1}^N \bigl[ \|B_t^\top \nabla f(B_t A_t; z_i)\|_F^2 + \|\nabla f(B_t A_t; z_i) A_t^\top\|_F^2 \bigr] \notag\\
&= \|B_t^\top G_t\|_F^2 + \|G_t A_t^\top\|_F^2  + \frac{1}{N} \sum_{i=1}^N \Bigl[ \|B_t^\top (\nabla f(B_t A_t; z_i) - G_t)\|_F^2 + \|(\nabla f(B_t A_t; z_i) - G_t) A_t^\top\|_F^2 \Bigr] \notag\\
&\le \|\nabla J_S(B_t, A_t)\|_F^2  + \bigl(\|B_t\|_2^2 + \|A_t\|_2^2\bigr) \frac{1}{N} \sum_{i=1}^N \|\nabla f(B_t A_t; z_i) - G_t\|_F^2\le \|\nabla J_S(B_t, A_t)\|_F^2 + C\sigma^2,   \label{eq:V_S_bound}
\end{align}
where we have used $\ebb[\xi^2]=(\ebb[\xi])^2+\ebb[(\xi-\ebb[\xi])^2]$. 
Moreover, we know
\[
\|B_t A_t\|_F\le \sqrt{r}\|B_t\|_2\|A_t\|_2\le \frac{\sqrt{r}(\|B_t\|_2^2+\|A_t\|_2^2)}{2}\le C\sqrt{r}/2=R.
\]
Thus, on $\mathcal{E}_{opt}$, every $(B_t, A_t)\in \mathcal{H}_{C,R}$. Applying Eq.~\eqref{eq:excess_local_class} for each $(B_t, A_t)$ and taking average over $T$ yields
\begin{align}
&\frac{1}{T} \sum_{t=1}^T \|\nabla J(B_t, A_t) - \nabla J_S(B_t, A_t)\|_F^2  \lesssim  \frac{\Gamma_{C,R} + \log\frac{8}{\delta}}{N} \left( \frac{1}{T} \sum_{t=1}^T V_S(B_t, A_t) \right) + \frac{C(b + LR)^2}{N^2} \big(\Gamma_{C,R} + \log\frac{8}{\delta}\big)^2\notag\\
&\lesssim \frac{\Gamma_{C,R} + \log\frac{8}{\delta}}{N} \left[ \frac{1}{T} \sum_{t=1}^T \|\nabla J_S(B_t, A_t)\|_F^2 + C\sigma^2 \right] + \frac{C(b + LR)^2}{N^2}\big(\Gamma_{C,R} + \log\frac{8}{\delta}\big)^2. \label{eq:excess-risk-mixed}
\end{align}
Combining it with Eq.~\eqref{eq:excess_opt}  and plugging back to Eq.~\eqref{eq:error-decomp} completes the proof.
\end{proof}

\begin{proof}[Proof of Theorem~\ref{thm:excess_risk_faster}]
Applying Theorem~\ref{thm:SGD-faster}
with failure probability $\delta/2$ gives an event
$\mathcal E_{\mathrm{opt}}$ satisfying
$\pbb(\mathcal E_{\mathrm{opt}})\ge1-\delta/2$
over the training sample and the SGD updates, on which
\begin{equation}\label{eq:fast-pop-optimization}
\frac1T\sum_{t=1}^T
\|\nabla J_S(B_t,A_t)\|_F^2
\le
\frac{\bigl(f_0+3/16\bigr)\log(8/\delta)}
     {\eta_0\sqrt T}.
\end{equation}
On the same event, for every $t\le T+1$,
\[
\|B_tA_t\|_F
\le\sqrt r\,\|B_tA_t\|_2
\le\sqrt r\,(\kappa+1)=R.
\]
Moreover, Lemma~\ref{lem:factor-decomposition}
and Eq.~\eqref{eq:faster-opt-induction} give
\[
\begin{aligned}
\|A_t\|_2^2+\|B_t\|_2^2
&\le
2\left(
\|B_tA_t\|_2+\|A_tA_t^\top-B_t^\top B_t\|_2
\right)\le
2\left(
\kappa+\|A_1A_1^\top-B_1^\top B_1\|_2+2
\right)
=C.
\end{aligned}
\]
Thus $(B_t,A_t)\in\mathcal H_{C,R}$ for every $t\le T+1$.

Applying
Theorem~\ref{thm:uniform-convergence} to $\mathcal H_{C,R}$
with failure probability $\delta/2$ gives an event
$\mathcal E_{\mathrm{gen}}$ satisfying
$\pbb_S(\mathcal E_{\mathrm{gen}})\ge1-\delta/2$.
The union bound yields
\[
\pbb(\mathcal E_{\mathrm{opt}}\cap\mathcal E_{\mathrm{gen}})\ge
1-\pbb(\mathcal E_{\mathrm{opt}}^c)
-\pbb_S(\mathcal E_{\mathrm{gen}}^c)\ge1-\delta.
\]

On this intersection, Eq.~\eqref{eq:V_S_bound} implies
$
V_S(B_t,A_t)
\le
\|\nabla J_S(B_t,A_t)\|_F^2+C\sigma^2.
$
Squaring the uniform convergence bound, applying it at each
iterate, and averaging over $t$ therefore gives
\[
\begin{aligned}
&\frac1T\sum_{t=1}^T
\|\nabla J(B_t,A_t)-\nabla J_S(B_t,A_t)\|_F^2\lesssim
\frac{\Gamma_{C,R}+\log\frac{8}{\delta}}{N}
\left(\frac1T\sum_{t=1}^T V_S(B_t,A_t)\right)
+
\frac{C(b\!+\!LR)^2}{N^2}
\left(\Gamma_{C,R}+\log\frac8\delta\right)^2\\
&\le
\frac{\Gamma_{C,R}+\log(8/\delta)}{N}
\left(
\frac1T\sum_{t=1}^T
\|\nabla J_S(B_t,A_t)\|_F^2+C\sigma^2
\right)+
\frac{C(b+LR)^2}{N^2}
\left(\Gamma_{C,R}\!+\!\log\frac8\delta\right)^2.
\end{aligned}
\]
Combining it with
Eq.~\eqref{eq:fast-pop-optimization} and plugging back to Eq.~\eqref{eq:error-decomp} completes the proof.
\end{proof}

\section{Experimental Details}
\subsection{Logistic Regression}

Following the CIFAR-10 logistic-regression setup of
\citet{mu2025convergence}, we study simultaneous LoRA-SGD
using a multinomial logistic classifier on fixed ResNet-18
features. CIFAR-10 contains $50{,}000$ training images and
$10{,}000$ test images across ten classes. We use a frozen
ResNet-18 \citep{he2016deep}, pretrained on ImageNet
\citep{deng2009imagenet} with the \texttt{IMAGENET1K\_V1}
checkpoint, to extract a $512$-dimensional feature vector
$\phi(x)$ from each image.  Each image
is resized to a shorter-side length of $256$ pixels,
center-cropped to $224\times224$, and normalized using channel
means $(0.485,0.456,0.406)$ and standard deviations
$(0.229,0.224,0.225)$. The classifier predicts
\[
p(y\mid x;B,A)
=
\left[
\operatorname{softmax}\bigl((W_0+BA)\phi(x)\bigr)
\right]_y,
\]
where $W_0\in\mathbb{R}^{10\times512}$ is a fixed random base
matrix, $A\in\mathbb{R}^{4\times512}$, and
$B\in\mathbb{R}^{10\times4}$. The entries of $W_0$ are sampled
independently from
$\operatorname{Unif}[-1/\sqrt{512},1/\sqrt{512}]$.
We initialize the entries of $A_1$ independently from
$\mathcal{N}(0,0.01^2)$ and set $B_1=0$. Only the
$4(512+10)=2{,}088$ factor parameters are trained, with
the update parameterized as $BA$ without additional scaling.
We minimize the empirical mean multiclass cross-entropy,
\[
J_S(B,A)
=
-\frac{1}{50{,}000}
\sum_{i=1}^{50{,}000}
\log p(y_i\mid x_i;B,A),
\]
using a minibatch size of $512$ and five paired random seeds
($21$--$25$). We compare three constant step sizes,
$\eta\in\{0.001,0.003,0.005\}$, and a decaying cosine schedule with closed form formula $\eta_t = \frac{0.005}{2}\big[1+\cos\bigl(\frac{\pi(t-1)}{T-1}\big)\big]$.
All four schedules are run for $20{,}000$ updates. Figure~\ref{fig:exp1-training} illustrates a trade-off between
optimization progress and factor growth. Among the constant schedules, smaller step sizes produce less factor growth, but the smallest step size, \(0.001\), also slows loss reduction and yields a higher terminal average squared empirical factor-gradient norm.  Cosine decay preserves the rapid initial
loss reduction of the constant-$0.005$ schedule while
limiting subsequent factor growth, achieving the lowest
terminal average squared empirical factor-gradient
norm. These observations support
using relatively large initial steps followed by gradual
step-size reduction to balance optimization progress,
factor growth, and stationarity.  We also note that the average squared empirical factor-gradient norms are small in the first few iterations. The reason is that $A_1\sim \mathcal{N}(0,0.01^2)$ and $B_1=0$, and therefore $\|\nabla J_S(B_t,A_t)\|_F^2=\|\nabla F_S(B_tA_t)A_t^\top\|_F^2+\|B_t^\top\nabla F_S(B_tA_t)\|_F^2$ are small for the first few iterations. As $\|A_t\|_F$ and $\|B_t\|_F$ are increasing, the term $\|\nabla J_S(B_t,A_t)\|_F^2$ first increases. By our theoretical analyses, LoRA-SGD guarantees a decay of squared empirical factor-gradient norms in the long run, which is consistent with the initial increase and subsequent decrease in the average \(\frac{1}{t}\sum_{k=1}^{t}\|\nabla J_S(B_k,A_k)\|_F^2\) shown in the figure.

\begin{figure}[htbp]
    \centering
    \includegraphics[width=0.8\linewidth]
    {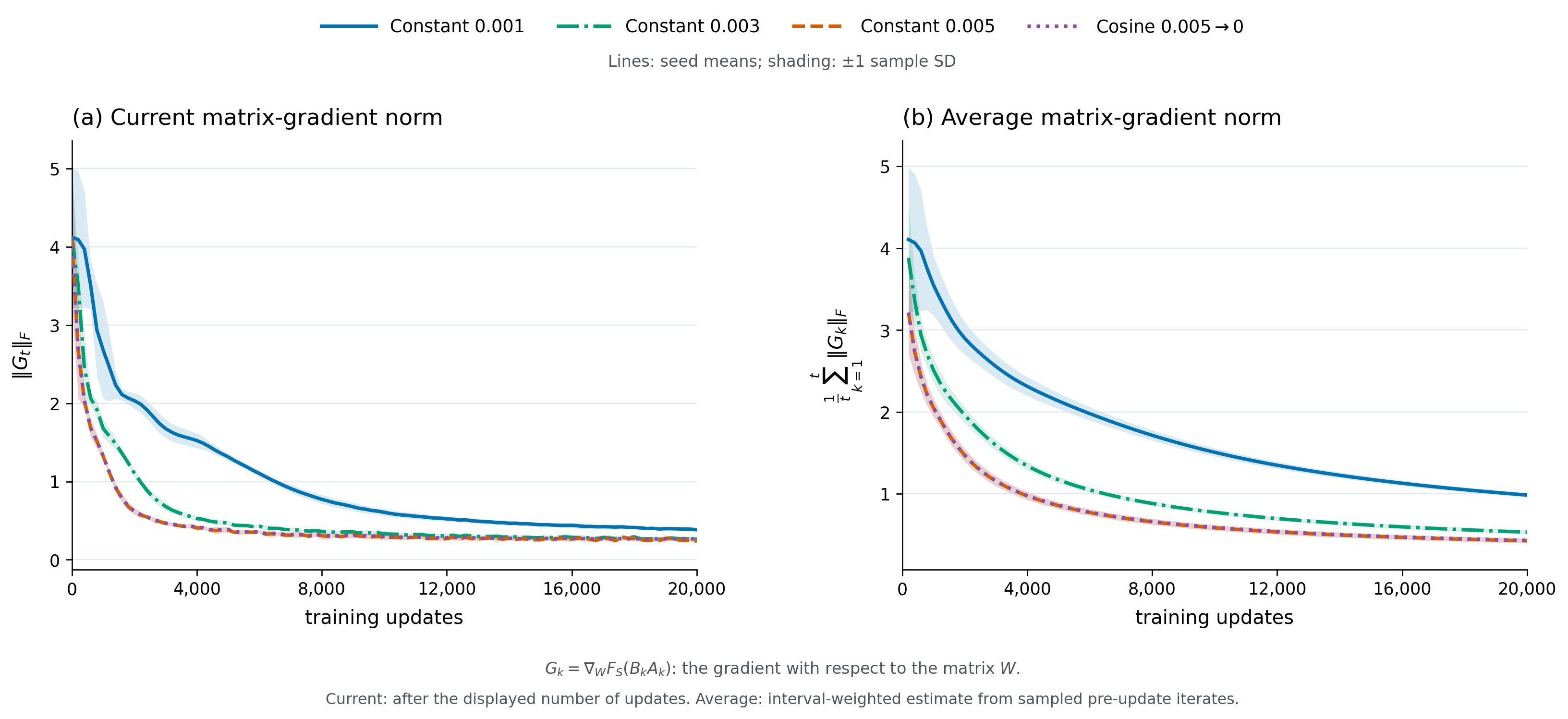}
    \caption{Empirical matrix-gradient diagnostics for rank-$4$
    LoRA-SGD on fixed ResNet-18 features of CIFAR-10:
    (a) the current gradient norm;
    (b) the cumulative average
    $\frac{1}{t}\sum_{k=1}^{t}\|G_k\|_F$.
    Curves show means across five paired seeds, with shaded bands
    indicating $\pm$ one sample standard deviation.}
    \label{fig:exp1-matrixgrad}
\end{figure}

We additionally measure the gradient with respect
to weight matrix,
$
G_t := \nabla_W F_S(B_tA_t),
$
where $W_0$ is the frozen base matrix. This diagnostic complements
the factor-gradient measurements: the full empirical gradients
with respect to $A$ and $B$ are $B_t^\top G_t$ and
$G_tA_t^\top$, respectively, and LoRA-SGD updates the factors
using minibatch estimates of these gradients.
Figure~\ref{fig:exp1-matrixgrad} reports the current
matrix-gradient norm and an estimate of its cumulative average,
$\frac{1}{t}\sum_{k=1}^{t}\|G_k\|_F$, under the same
experimental settings as Figure~\ref{fig:exp1-training}. The curve shows that the empirical matrix-gradient norm generally decreases over the displayed horizon.

\begin{figure}[htbp]
    \centering
    \includegraphics[width=0.8\linewidth]
    {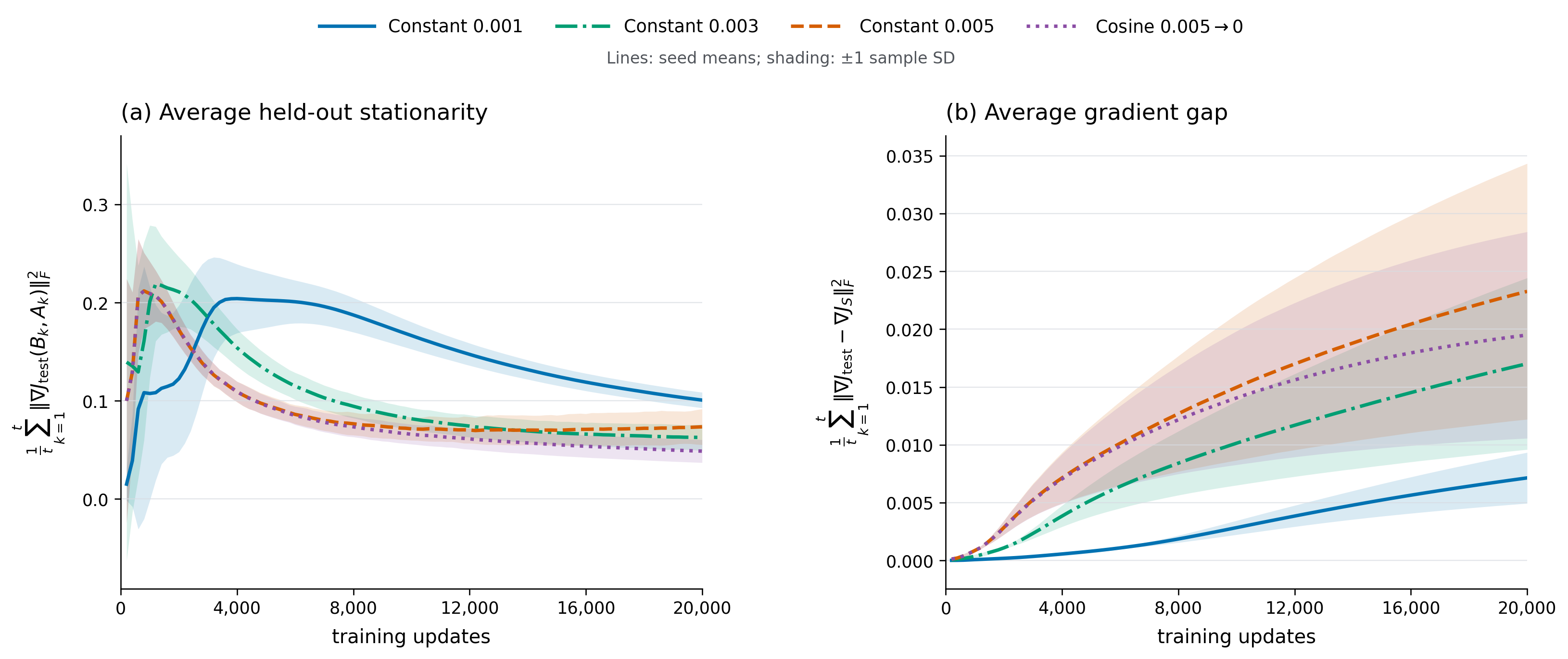}
    \caption{Held-out gradient for the same
    four learning-rate schedules:
    (a) the average squared held-out
    factor-gradient norm;
    (b) the average squared train--test
    factor-gradient gap.
    Curves show means across five paired seeds, with
    shaded bands indicating $\pm$ one sample standard
    deviation.}
    \label{fig:population_gradient}
\end{figure}

To examine how empirical stationarity carries over to
held-out data, we evaluate the same iterates on the
$10{,}000$ CIFAR-10 test examples, using the full-test
factor gradient as a finite-sample proxy for the
population factor gradient.
Figure~\ref{fig:population_gradient} reports the
average squared held-out factor-gradient norm
and the average squared train--test
factor-gradient gap. The held-out curves broadly follow the corresponding empirical trends. The average squared gradient gap
remains nonzero and generally increases over the
observed training period. The early increase in the average squared held-out factor-gradient norm is consistent with the same factor-scaling mechanism described above, since the held-out factor gradients involve multiplication by the same evolving low-rank factors \(A_t\) and \(B_t\).

\subsection{ViT Fine-Tuning}

Following the ViT fine-tuning setup of \citep{anonymous2027convergence}, we examine the relationship between factor growth and stochastic-gradient noise. We use an ImageNet-21k-pretrained ViT-B/16
on CIFAR-100, inserting a LoRA adapter into the final transformer
block's MLP output projection. Of the original training set,
$5{,}000$ examples are reserved for classifier warmup and
learning-rate selection, and the remaining $45{,}000$ are used
for LoRA-SGD. The $10{,}000$ test examples are retained for
evaluation. After classifier warmup, all parameters except
$A$ and $B$ are frozen. Table~\ref{tab:vit_hyperparameters}
summarizes the hyperparameters.

\begin{table}[t]
    \centering
    \caption{Hyperparameters for the ViT experiment.}
    \label{tab:vit_hyperparameters}
    \small
    \begin{tabular}{ll}
        \hline
        \textbf{Hyperparameter} & \textbf{Value} \\
        \hline
        Adapter rank & $4$ \\
        Constant learning rate & $0.01$ \\
        Training updates & $20{,}000$ \\
        Batch sizes (train; diagnostic) & $64$; $\{16,64,256\}$ \\
        Random seeds & $13,14,15,16,17$ \\
        \hline
    \end{tabular}
\end{table}

\begin{figure}[htbp]
    \centering
    \includegraphics[width=0.7\linewidth]
    {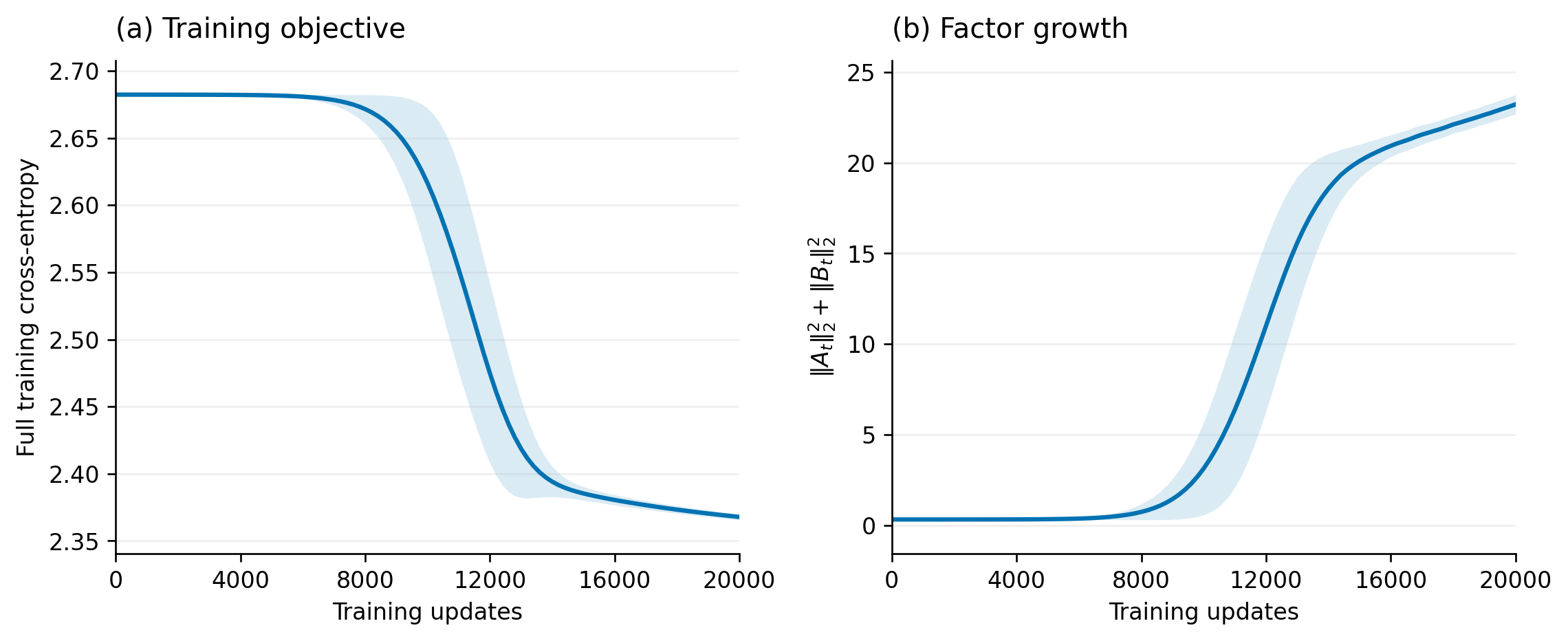}
    \caption{
    ViT training dynamics:
    (a) full-training cross-entropy;
    (b) $\|A_t\|_2^2+\|B_t\|_2^2$.
    Curves show means across five seeds, with shaded bands
    indicating $\pm$ one sample standard deviation.
    }
    \label{fig:vit_training}
\end{figure}

Figure~\ref{fig:vit_training} shows the full-training
cross-entropy and the sum of squared spectral norms,
$\|A_t\|_2^2+\|B_t\|_2^2$, recorded every $200$ updates.
Over the displayed horizon, the training loss decreases
while the factor norms grow. Because stochastic factor-gradient noise involves multiplication of the weight-gradient noise by the current factors, this growth may amplify noise in the factor updates even as optimization progresses. We therefore measure both weight-gradient and factor-gradient noise along the training trajectory to examine whether this amplification occurs in practice.

\begin{figure}[htbp]
    \centering
    \includegraphics[width=0.7\linewidth]
    {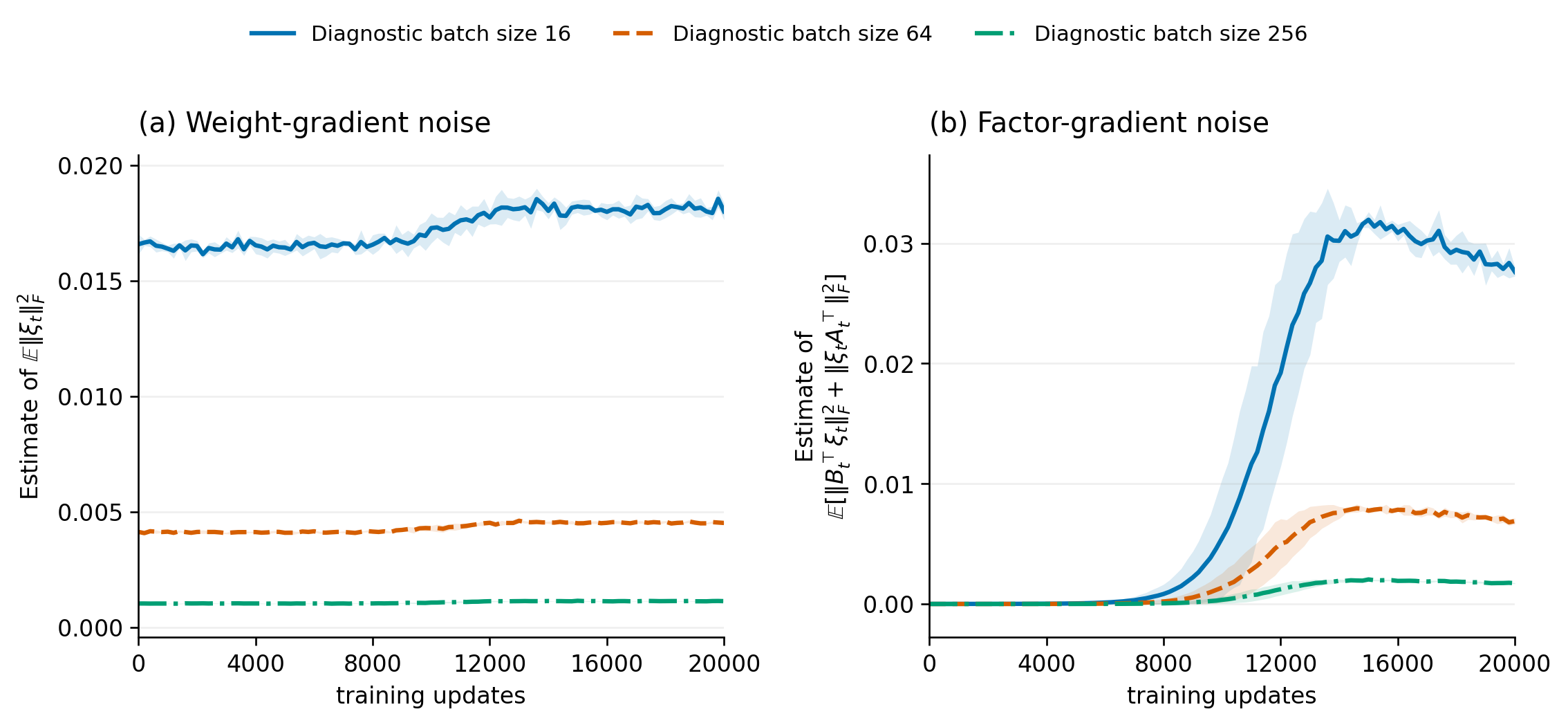}
    \caption{
    Gradient-noise measurements:
    (a) estimated weight-gradient variance;
    (b) estimated factor-gradient variance.
     Curves show means across five seeds, with shaded bands indicating ± one sample standard deviation. 
    }
    \label{fig:vit_noise}
\end{figure}

At each checkpoint, we estimate gradient-noise variances using
$32$ independent minibatch pairs for each diagnostic batch size.
All diagnostic sizes are evaluated at the same iterate within
each run. For these measurements, $g_t$ denotes the gradient
averaged over a diagnostic minibatch,
$G_t=\nabla F_S(B_tA_t)$ is the weight gradient,
and $\xi_t=g_t-G_t$. Figure~\ref{fig:vit_noise} report the
estimated weight-gradient and factor-gradient noise variances,
respectively. We use diagnostic batch size $64$ in this panel.
The estimated weight-gradient variance remains approximately
stable, whereas the factor-gradient variance increases
substantially. 

\subsection{LoRA fine-tuning on SST-2}

\begin{figure}[t]
    \centering
    \includegraphics[width=0.8\linewidth]{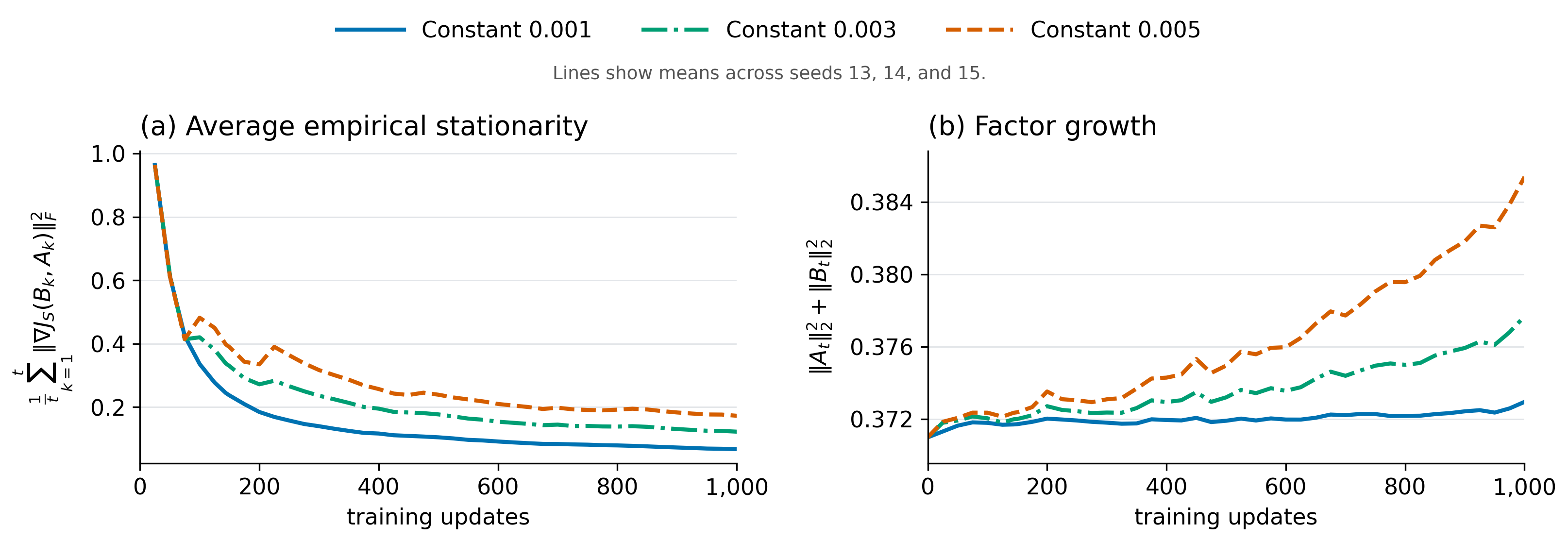}
    \caption{%
        LoRA-SGD fine-tuning of RoBERTa-base on SST-2 over $1{,}000$
        updates with constant learning rates
        $\eta\in\{0.001,0.003,0.005\}$.
        Panel~(a) shows the averaged squared empirical factor-gradient norm.
        Panel~(b) shows $\|A_t\|_2^2+\|B_t\|_2^2$.
        Each curve is the mean over seeds $13$, $14$, and $15$.
    }
    \label{fig:sst-2}
\end{figure}

We investigate the empirical stationarity of LoRA-SGD when fine-tuning
RoBERTa-base for binary sentiment classification on SST-2. We introduce
a rank-four update $W=BA$ in the value projection of the final
self-attention block and initialize $B_1=0$. We first fit the
classification head on a pilot sample of $2{,}048$ training examples.
We then freeze the head and all pretrained weights and train only the
LoRA factors on a disjoint sample of $1{,}024$ examples, using minibatches
of size $32$. To verify Assumption~\ref{ass:sublevel}, we define
the per-example objective
\[
f(W;z)
=
\ell_{\mathrm{CE}}(W;z)
+
(U+1)\bigl(\|W\|_F-1\bigr)_+^2,
\qquad (s)_+=\max\{s,0\},
\]
where $U$ is a uniform upper bound on the initial cross-entropy loss.
We compute $U$ from the frozen classification head. Let $h$ be the feature vector entering the classifier's final linear
layer. With dropout disabled, each entry of $h$ is the output of
$\tanh$ activation, so $\|h\|_\infty\le 1$. The score for class $j\in\{0,1\}$ is
$s_j=w_j^\top h+c_j$, where $w_j$ and $c_j$ are its weight vector and
bias. Thus,
\[
|s_1-s_0|
=\bigl|(w_1-w_0)^\top h+c_1-c_0\bigr|
\le \|w_1-w_0\|_1+|c_1-c_0|.
\]
For either label $y$, the cross-entropy loss is
$\log(1+\exp(s_{1-y}-s_y))$. It is therefore bounded by
\[
U=\log\!\left(1+\exp\!\left(\|w_1-w_0\|_1+|c_1-c_0|\right)\right).
\]
Since $B_1A_1=0$, any $W=BA$ satisfying $f(W;z)\le f(0;z)$ obeys
\[
(U+1)\bigl(\|W\|_F-1\bigr)_+^2
\le f(W;z)\le f(0;z)\le U.
\]
Consequently,
$\|BA\|_2\le\|BA\|_F\le 1+\sqrt{U/(U+1)}<2$, and
Assumption~\ref{ass:sublevel} holds with $\kappa=2$. In Figure~\ref{fig:sst-2}, we compare three constant learning rates,
$\eta\in\{0.001,0.003,0.005\}$, over three random seeds \(13,14,15\) for $1{,}000$ updates. We evaluate the full empirical factor gradient and the spectral norms
of the LoRA factors for every 25 SGD updates. We estimate the averaged squared
factor-gradient norm by weighting each checkpoint value by the number
of updates until the next checkpoint. Across all three learning rates, the average squared empirical
factor-gradient norm drops sharply during the first $100$ updates and then
declines more gradually. By update $1{,}000$, the smallest learning rate
($\eta=0.001$) yields both the lowest average squared factor-gradient norm
and the smallest increase in $\|A_t\|_2^2+\|B_t\|_2^2$.

\end{document}